\documentclass[10pt]{article}
\usepackage[letterpaper,textwidth=6.57in,textheight=9.35in,centering,footskip=28pt]{geometry}
\usepackage[authoryear,round]{natbib}
\makeatletter
\renewcommand{\section}{\@startsection{section}{1}{0pt}%
  {-11pt plus -2pt minus -2pt}{5pt plus 1pt minus 1pt}{\large\bfseries}}
\renewcommand{\subsection}{\@startsection{subsection}{2}{0pt}%
  {-8pt plus -1pt minus -1pt}{3pt plus 1pt minus 1pt}{\normalsize\bfseries}}
\renewcommand{\paragraph}{\@startsection{paragraph}{4}{0pt}%
  {-6pt plus -1pt minus -1pt}{-0.8em}{\normalsize\bfseries}}
\usepackage{color}
\definecolor{QluonBlue}{rgb}{0.02745,0.20784,0.48235}
\definecolor{QluonRed}{rgb}{0.76078,0.11373,0.23137}
\renewcommand{\maketitle}{%
  \begingroup
  \centering
  \setlength{\parskip}{0pt}%
  \vspace*{5pt}%
  {\LARGE\bfseries\color{QluonBlue}\@title\par}%
  \vspace{16pt}%
  {\large\@author\par}%
  \vspace{12pt}%
  \noindent\hbox to \linewidth{\hfil
    {\color{QluonBlue}\rule{0.36\linewidth}{0.7pt}}%
    {\color{QluonRed}\rule{0.10\linewidth}{1.7pt}}%
    {\color{QluonBlue}\rule{0.36\linewidth}{0.7pt}}\hfil}\par
  \endgroup
}
\renewenvironment{abstract}{%
  \par\addvspace{12pt}%
  {\centering\large\bfseries Abstract\par}%
  \vspace{2pt}%
  \setlength{\leftskip}{22pt}%
  \setlength{\rightskip}{22pt}%
  \setlength{\parindent}{0pt}%
  \fontsize{10}{11.8}\selectfont\noindent\ignorespaces
}{\par\addvspace{9pt}}
\makeatother
\usepackage{amsmath,amssymb,booktabs,graphicx}
\usepackage[hidelinks]{hyperref}
\hypersetup{pdftitle={When Prediction Errors Are Predictable: Temporal Residual Correction and Numerical Precision in Language Model Fine-Tuning},pdfauthor={Anis Radianis},pdfsubject={One-step loss forecasting during language model fine-tuning}}
\ifdefined\pdfinfoomitdate\pdfinfoomitdate=1\fi
\ifdefined\pdftrailerid\pdftrailerid{}\fi
\ifdefined\pdfsuppressptexinfo\pdfsuppressptexinfo=15\fi
\title{When Prediction Errors Are Predictable:\\[4pt]
{\color{black}\Large\mdseries Temporal Residual Correction and Numerical Precision\\[-1pt]
in Language Model Fine-Tuning}}
\author{\textbf{Anis Radianis}\\[2pt]{\normalsize\color{QluonBlue}Qluon}}
\date{}
\begin{document}
\maketitle
\begin{abstract}
\setlength{\leftskip}{4pt}\setlength{\rightskip}{4pt}\setlength{\parskip}{2pt}\fontsize{9.5}{10.8}\selectfont
During language model fine-tuning, the errors made when predicting the effect of one training step can help predict the next. However, an important question remains unresolved. Do these errors contain information about how the model is learning, or do they partly reflect how learning is measured? Distinguishing these possibilities is essential because both can improve apparent prediction accuracy.

We investigate this question across 195 short fine-tuning runs involving three language models. We use past prediction errors to correct linear forecasts and independently measure the curvature of the loss landscape. By comparing training histories, removing temporal trends and evaluating unchanged forecasts at different numerical precisions, we examine the sources and limits of predictability.

With fresh evaluation examples and FP32 measurements, historical correction reduced mean absolute error by 39.89\%. Past errors anticipated changes in curvature, although direct curvature measurement remained more accurate. Predictability beyond training trends varied across datasets, and individual training histories showed no consistent advantage over those of other runs.

We further demonstrate that numerical precision alone can reverse the ranking of forecasting methods. In an exploratory comparison using fixed evaluation examples, changing the scoring precision from BF16 to FP32 reversed the preferred method in all 45 runs. Only one reversal occurred when evaluation examples rotated.

Our central contribution is to distinguish the predictability of training dynamics from the predictability introduced by their measurement. A forecast can capture genuine information about learning while its apparent superiority depends on numerical precision. These findings establish why evaluating a forecasting method requires examining both what it predicts and how its accuracy is measured.
\end{abstract}

\section{Can an earlier error improve the next forecast?}
Suppose we predict that one training step will lower loss by 10 units. It falls by 6. We were too optimistic by 4. If our next forecast is a drop of 9, should we subtract 4 and predict a drop of 5?

The answer depends on why we missed. Loss might fall quickly at first and then slow down during each step. If we keep assuming the initial rate will hold, we will keep predicting too large a drop. But if a noisy reading made the first drop look too small, the same correction could make our next forecast worse.

We measure loss on a set of examples called the \emph{monitor}. Each example contains a sequence of tokens, such as words or parts of words. Lower loss means the model assigns higher probability to the next tokens on average. The optimizer chooses the update. We compare forecasts of that same update without changing it.

\medskip
A noisy reading can itself make the next error predictable. When we reuse examples, one step's final loss is the next step's starting loss. A reading that is too high makes one drop look smaller and the next look larger. A forecast can exploit that pattern without telling us how the loss curve bends.

We compare past errors with a direct measure of curvature to see whether they anticipate changes in slope on fresh examples. Comparing runs at the same training step helps us ask how much information is specific to one run. We also examine what remains after removing a training trend.

Finally, we hold the forecasts and updates fixed while changing the precision used to score them. This lets us test whether the measurement alone can change which forecast we would choose. We also ask whether smaller errors translate into better warnings of increases in loss.

\clearpage
\section{How to forecast the effect of one update}

\subsection{Three ways to predict the next change in loss}
\textbf{Use the starting slope.} Before a step, we know how far the optimizer plans to move and in which direction. The gradient tells us how fast loss changes in that direction at the start. Assuming that rate stays constant gives the \emph{linear forecast}.

\textbf{Use recent errors.} We adjust the linear forecast by how much it missed on earlier steps. We give more weight to recent misses (Section~2.3).
 
\textbf{Measure curvature directly.} Curvature tells us how fast the slope changes along the proposed step. We calculate a second-order term with a Hessian-vector product (HVP), avoiding the full Hessian \citep{ref8}. Adding this term to the linear forecast gives the \emph{HVP forecast}.

\subsection{What earlier work tells us about this problem}

\paragraph{Why measure the size of each miss?}
Scaling laws relate loss to the learning rate schedule \citep{tissue}. Loss change allocation assigns an observed change to individual parameters \citep{lan}. Influence methods connect predictions to training examples \citep{koh,ref9}. Here we ask how far loss will move after one proposed step.

On GPT-2, adding curvature made little difference to the correlation between predicted and observed changes in validation loss \citep[Appendix E.2.2, Fig.~8]{ref11}. GREATS found a clearer improvement when comparing candidate batches at a fixed step \citep[Figure 1]{greats}. Even a forecast that doubles every change can correlate perfectly with the observations. We measure how far each forecast misses.

\paragraph{What can one step tell us about the next?}
Limited-memory quasi-Newton methods update a matrix approximation from recent changes in parameters and gradients \citep{nocedal}. Sophia periodically estimates the Hessian diagonal and smooths the estimates to scale updates \citep{sophia}. GeN probes loss along a proposed direction to choose a learning rate \citep{gen}. \citet{kimlee} use forward evaluations to measure curvature along that direction and study stability.

\citet[Eq.~9]{mishkin} use the magnitude of the linear forecast error, scaled by the squared step length, to study convergence. Their measure describes smoothness along a step the optimizer has already taken.

We use the sign of the error to tell whether the forecast was too high or too low. We ask whether earlier errors predict the next curvature term, which we can measure directly with an HVP. Comparing runs at the same step helps us identify shared patterns.

\paragraph{Is the forecast consistently biased?}
Past errors can reveal dependence over time \citep[Chapters 5 and 8]{ref4}. Weather forecasters use decaying averages to correct bias \citep{cui}. \citet{ilhan} use past errors for nonlinear online prediction. We vary how much history we use and how precisely we measure loss. Shuffling errors preserves the average bias and tests how much their order matters.

\paragraph{Does the forecast choose the step?}
Adam's state affects data attribution \citep{ding}, and gradients can guide data selection \citep{ref12,filter}. Probabilistic line searches use noisy observations to choose a step \citep{line}. K-FAC compares predicted and observed improvements to adjust damping \citep[Appendix E.5]{ref7}. In our tests, the optimizer has already chosen the step when we make the forecast.

\paragraph{Why might precision matter?}
Prior work studies low-precision training and stochastic rounding \citep{mixed,zamirai,ozkara}. We vary the precision of loss readings while holding training fixed. Two successive changes can share a noisy reading, as in financial returns \citep{yu}. We derive how this affects a moving average of errors.
\clearpage

\subsection{How we correct a forecast}
We write drops as negative changes. The forecast error, or \emph{residual}, is the actual change minus the predicted change. Here $-6-(-10)=+4$. Adding $+4$ to the next forecast changes $-9$ to $-5$.

Our \emph{exponential moving average} (EMA) starts with the first error. We leave step one uncorrected and use the full error at step two. After that, the newest error and the previous average each receive half the weight. If the second uncorrected forecast misses by $+2$, the third correction is $(4+2)/2=+3$.

We forecast before each step and update the average afterward, always using the error of the \emph{uncorrected} forecast. The linear and HVP forecasts have separate histories.

The adaptive controller can set its step scale to zero. We call the step \emph{inactive} because only weight decay can still move the model. A rule we call \emph{gated EMA} skips the correction on inactive steps but still records the error (Appendix~\ref{app:methods}).

\subsection{How does measurement precision affect a forecast?}
We use loss readings twice. \emph{Feedback} supplies past errors for the correction. \emph{Scoring} tells us how accurate the next forecast was. We try higher precision (FP32) and lower precision (BF16) for each. The four combinations distinguish a poor forecast from a noisy score.

We store the frozen weights in 16-bit bfloat16 (BF16) and the trainable adapters in 32-bit floating point (FP32). We disable dropout and TF32. In the main study we compute derivatives through this mixed-precision model. For the FP32 reference, we convert the same frozen weights to FP32, synchronize the adapters and recompute loss. Conversion cannot restore lost precision. Both paths compute cross-entropy on FP32 logits. A \emph{BF16 reading} refers to the computation that produced those logits.

In the follow-up we also computed the slope and curvature on the FP32 copy. We call the measurements \emph{matched} when derivatives, feedback and scoring all use this copy. The training gradients, proposed updates and resulting weights stay the same within each run.

\section{How we made the comparisons fair}
The three studies covered 195 runs of 100 steps each, or 19,500 updates. Study 1 paired 45 standard AdamW runs with 45 adaptive controller runs and varied the evaluation examples in 30 additional runs (Table~\ref{tab:design}). Study 2 used 45 AdamW runs to vary derivative precision and rotate sets of examples, or \emph{panels}. Study 3 used a fresh panel at every step in 30 AdamW runs (Section~\ref{sec:fresh}). Earlier development runs are separate.

The optimizer applied each update once. For Study 1, we replayed 30 methods on the same recorded proposals, derivatives and loss readings. At each step they could use the current proposal and only the history available before it.

\subsection{What did the models learn from?}
We used Qwen2.5-1.5B \citep{ref10}, SmolLM2-1.7B \citep{ref0} and Pythia-1.4B-deduped \citep{ref1}. We kept the base weights fixed and trained small, low-rank updates called LoRA adapters \citep{ref3}. We used rank 4 and scaling factor $8/4$ on the query and value projections in every attention layer. A 64-token block supplied 63 next-token targets per step.

The first two studies used AG News articles \citep{ref13}, GSM8K questions \citep{ref2} and IMDb movie reviews \citep{ref6}. We measured next-token loss on text prefixes. Math accuracy and sentiment classification were outside the scope of the evaluation.

\clearpage
\begin{table}[!htb]\centering\caption{Study 1. Each of the 90 original runs lasted 100 steps. The sensitivity check reused ten controller runs and added 30 runs. A panel is a fixed set of examples.}\label{tab:design}\setlength{\tabcolsep}{4pt}\small\begin{tabular}{lrrrrr}\toprule
Comparison & Models & Datasets & Seeds & New runs & Updates \\\midrule
Standard AdamW & 3 & 3 & 5 & 45 & 4,500 \\
Adaptive controller & 3 & 3 & 5 & 45 & 4,500 \\
Alternative panels & 2 & 1 & 5 & 30 & 3,000 \\
Total &  &  &  & 120 & 12,000 \\
\bottomrule\end{tabular}\end{table}
Each of the nine model and dataset combinations contributed five pairs of runs. A random seed controls choices such as the initial adapter weights and the order of the examples. Within a pair, both optimizers started with the same adapters, trained on identical records in the same order and shared a monitor. Within each dataset, seeds 11041--11045 used disjoint training records but shared a monitor. For two models on GSM8K we also varied the monitor and a separate reference set independently.

\subsection{Which examples can influence an update?}
Standard AdamW chooses an update using the training gradient and its internal state \citep{ref5}. It never sees the monitor. Its runs therefore let us test whether errors remain predictable when the evaluation examples have no say in the update.

The controller starts from AdamW statistics. It can turn or shorten the step to limit loss on the reference set. Every ten steps it refreshes the gradients on both the monitor and the reference set, each containing eight blocks. Both gradients help determine the update.

Both optimizers used a nominal learning rate of $1.5\times10^{-4}$. We reserved separate validation and retention sets of 48 blocks each for checks at the end of training. Appendix~\ref{app:design} describes the controller and verifies that AdamW applied the update it proposed.

\subsection{What counts as an improvement?}
In our example, the predicted drop of 10 missed the observed drop of 6 by 4 units. A predicted drop of 2 would also miss by 4. We average these distances, ignoring their signs, to obtain the \emph{mean absolute error} (MAE).

We pool absolute errors across the same observations, including runs where the original forecast was exactly right. The percentage gain is $100(1-\mathrm{MAE}_{\rm candidate}/\mathrm{MAE}_{\rm reference})$. A positive gain means a smaller forecast error. We measure MAE in millionths of a nat per token ($\mu$nat/token).

Development runs guided our choice of EMA weight and when to skip a correction (Section~\ref{sec:early}). Before the main study we chose six primary comparisons using FP32 feedback and scoring (Table~\ref{tab:tests}). We used 10,000 bootstrap resamples of paired runs for intervals. Appendix~\ref{app:design} gives the sign tests, dependence assumptions and seed-level checks.

Other rankings and precision comparisons in the main study are descriptive. We added the shuffling and absolute-error analyses after seeing the results. Appendix~\ref{app:all} lists all 30 rules.

\subsection{How we tested the effect of reusing examples}
We used five new seeds per model and dataset. For each AdamW update we computed both mixed-precision and FP32 derivatives. With \emph{fixed} monitoring we kept separate error histories for two panels of eight text blocks and averaged their MAEs within a run. With \emph{rotating} monitoring we cycled through eight disjoint panels, carrying one history across panel changes.

Within a step, we always measured loss \emph{on the same examples before and after the update}. Changing the text halfway through could make a change in difficulty look like a training effect. We specified twelve paired comparisons before these runs (Appendix~\ref{app:rep}).

In exploratory tests we asked whether past errors predicted the current curvature term. We changed whose errors we used, how we averaged them and whether we adjusted for step size. We also left out each model family in turn (Section~\ref{sec:past}).

\clearpage
\section{When does correcting a forecast help?}
\subsection{Past errors improved the linear forecast in all 45 AdamW runs}\label{sec:order}

In Study 1, we measured loss in FP32 on a fixed set of examples but computed the derivatives in mixed precision. The linear forecast missed by 106.85 $\mu$nat/token on average. Direct curvature reduced the error to 83.34. Correcting the linear forecast with past errors reduced it to 60.12, a gain of 43.74\% over linear and 27.86\% over HVP. The correction beat linear in all 45 AdamW runs and HVP in 42 (Table~\ref{tab:tests}).

The average loss change had a magnitude of 2,404.12 $\mu$nat/token. The forecast error fell from 4.44\% of that amount to 2.50\%. The gain remained positive when we left out any one model or dataset. Section~\ref{sec:rep} shows why direct curvature did better when we also computed derivatives in FP32.

\begin{table}[!htb]\centering\caption{Six planned FP32 comparisons, each over 45 paired runs. Read W/T/L as wins, ties and losses for the first rule. Positive differences favor that rule. Differences and 95\% bootstrap intervals use $\mu$nat/token. The scaled two-step rule adjusts the previous two errors for update size (Appendix~\ref{app:methods}).}\label{tab:tests}\setlength{\tabcolsep}{4pt}\small\begin{tabular}{llrrrr}\toprule
Optimizer & Comparison & W/T/L & Gain & Difference & 95\% interval \\\midrule
AdamW & EMA vs linear & 45/0/0 & 43.74\% & 46.73 & [37.03, 56.68] \\
AdamW & EMA vs HVP & 42/0/3 & 27.86\% & 23.22 & [16.45, 30.54] \\
Controller & EMA vs linear & 39/3/3 & 34.58\% & 28.52 & [21.18, 36.47] \\
Controller & Gated vs EMA & 21/24/0 & 3.96\% & 2.14 & [1.19, 3.22] \\
Controller & Gated vs linear & 41/4/0 & 37.17\% & 30.66 & [23.20, 38.72] \\
Controller & Gated vs scaled two-step & 33/4/8 & 8.25\% & 4.66 & [2.18, 8.00] \\
\bottomrule\end{tabular}\end{table}
\paragraph{Could a constant bias explain the gain?}
A forecast that usually predicts too large a drop could benefit from a simple average of all past errors. On AdamW, weighting all errors equally reduced MAE by 17.95\%. Giving more weight to recent errors with EMA reduced it by 43.74\%.

To test whether order mattered, we shuffled the signed linear errors 1,000 times within each run and recomputed EMA. This post hoc test keeps the same errors and the same average bias. Shuffling within successive ten-step blocks left a 32.76\% gain. Shuffling across the full run left just 1.23\%.

For the controller, the gain fell from 34.58\% in time order to 21.59\% within blocks and $-10.69\%$ with a full shuffle. Shuffling can bring future errors forward, so these are offline checks. A separate audit moved whole ten-step blocks, keeping neighbors together inside each block. This preserved a 36.09\% gain on AdamW (Appendix~\ref{app:rep}).

\paragraph{What if the forecast already includes curvature?}
We also tried correcting HVP with its own past errors. On AdamW, MAE fell from 83.34 to 58.17 $\mu$nat/token, a 30.20\% reduction. This was only 3.25\% better than the corrected linear forecast. On the controller, correcting HVP reduced its error by 25.77\% (Appendix~\ref{app:all}). These exploratory results use mixed-precision derivatives. Section~\ref{sec:rep} shows what changes when derivatives and loss readings both use FP32.

\subsection{When the optimizer barely moves, the last error can be too large}\label{sec:activity}
Skipping the correction on inactive steps reduced MAE by 3.96\% relative to ordinary EMA across the 45 controller runs. Gated EMA improved 21 runs and tied the other 24 (Table~\ref{tab:tests}).

Consider Qwen on GSM8K. With FP32 readings, ordinary EMA reduced error by 63.05\% for AdamW but raised it by 60.91\% for the controller (Table~\ref{tab:activity}). The controller took an adaptive step only three times in 500 decisions. On the remaining steps only weight decay could change the adapters, and loss barely moved.

The large percentage reflects a small change in absolute terms. The controller's MAE rose from 0.222 to 0.357 $\mu$nat/token with ordinary EMA. Gating brought it back to 0.221. AdamW always has scale one, so ordinary and gated EMA make identical forecasts there.

\begin{table}[!htb]\centering\caption{Percentage reduction in FP32 error relative to each optimizer's linear forecast. The last two columns show how much gating helped relative to linear and how often the controller chose a positive adaptive scale.}\label{tab:activity}\setlength{\tabcolsep}{4pt}\small\begin{tabular}{llrrrr}\toprule
Model & Text & AdamW EMA & Controller EMA & Gated & Active \\\midrule
Qwen & AG News & 63.27 & 59.06 & 59.15 & 99.0\% \\
Qwen & GSM8K & 63.05 & $-$60.91 & 0.34 & 0.6\% \\
Qwen & IMDb & 72.42 & 71.39 & 71.39 & 100.0\% \\
SmolLM2 & AG News & 54.79 & 53.55 & 53.55 & 100.0\% \\
SmolLM2 & GSM8K & 54.40 & 44.53 & 49.33 & 86.8\% \\
SmolLM2 & IMDb & 45.21 & 52.20 & 52.20 & 100.0\% \\
Pythia & AG News & 23.10 & 20.60 & 23.04 & 95.2\% \\
Pythia & GSM8K & 29.75 & 14.56 & 20.25 & 85.2\% \\
Pythia & IMDb & 25.38 & 17.69 & 19.65 & 97.2\% \\
\bottomrule\end{tabular}\end{table}
Gating changed none of the 3,820 active forecasts. On the 680 inactive steps, ordinary EMA added 14.13 $\mu$nat/token of error on average. Removing that penalty explains the entire gain of 2.14 $\mu$nat/token across all 4,500 steps (Appendix~\ref{app:decomp}).

\paragraph{Would different examples change this result?}
For Qwen and SmolLM2 on GSM8K, we paired each of two monitors with each of two reference sets. Each pairing used the same five seeds. Because the controller consults both sets, a different pairing could change both the update and the loss we were trying to predict.

\begin{table}[!htb]\centering\caption{GSM8K sensitivity check. The first digit selects the monitor and the second selects the reference set. P00 denotes the original runs. Errors are in $\mu$nat/token.}\label{tab:panel}\setlength{\tabcolsep}{4pt}\small\begin{tabular}{lrrrrr}\toprule
Pair & Qwen active & Qwen EMA & SmolLM2 active & SmolLM2 EMA & SmolLM2 gated \\\midrule
P00 & 0.6\% & 0.357 & 86.8\% & 65.60 & 59.92 \\
P01 & 0.6\% & 0.357 & 83.4\% & 62.67 & 57.87 \\
P10 & 0.6\% & 0.157 & 85.0\% & 77.08 & 66.27 \\
P11 & 0.6\% & 0.157 & 85.0\% & 78.45 & 68.15 \\
\bottomrule\end{tabular}\end{table}
Qwen remained nearly inactive in all four pairings (Table~\ref{tab:panel}). For SmolLM2, changing the monitored text changed forecast accuracy even when activity barely moved. For neither model did the marginal change in activity reach the planned threshold of five percentage points. This test covers only these four pairings.

\begin{figure}[!htb]\centering\includegraphics[width=\linewidth]{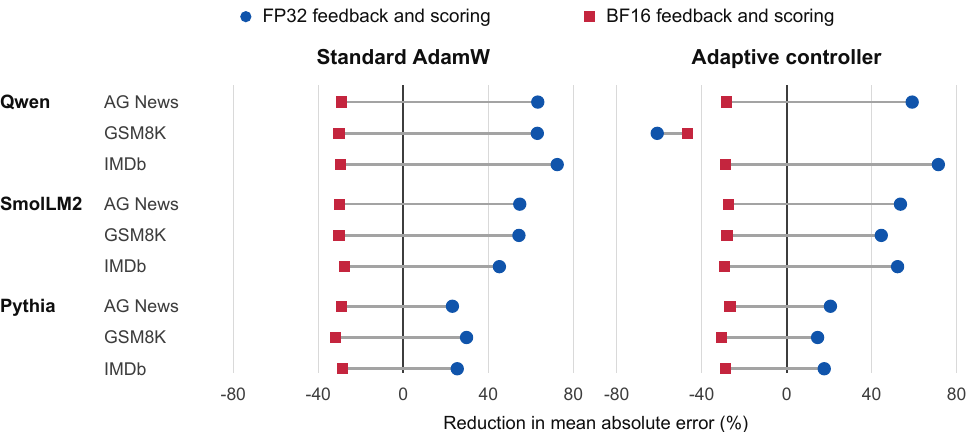}\caption{Each line connects two evaluations of the same five runs. Points to the right of zero mean that EMA reduced error. Blue circles show FP32 feedback and scoring, red squares BF16. EMA helped in 17 of 18 FP32 settings and in none of the BF16 settings.}\label{fig:paired}\end{figure}

\paragraph{What if we keep the updates fixed?} Figure~\ref{fig:paired} compares the same steps at two levels of measurement precision. Only the loss readings change.

\clearpage
\subsection{Changing how we measured loss reversed the result}\label{sec:precision}
We compared 18 combinations of model, dataset and optimizer. With FP32 feedback and scoring, EMA helped in 17. With BF16 for both, EMA raised error by 26.65\% to 46.71\% in all 18 (Figure~\ref{fig:paired}). Only the nearly inactive Qwen controller on GSM8K lost accuracy at both precisions.

\paragraph{Feedback or scoring?}
On AdamW, switching only feedback to BF16 raised EMA error from 60.12 to 1,550.85 $\mu$nat/token when scored in FP32. Switching only scoring to BF16 made EMA and linear look almost identical (Table~\ref{tab:prec}). Noisy feedback can spoil the next forecast. Noisy scoring can hide an improvement.

\begin{table}[!htb]\centering\caption{MAE in $\mu$nat/token, pooling 45 runs per row. The exploratory AR(2) forecast fits separate weights to the two most recent errors.}\label{tab:prec}\setlength{\tabcolsep}{4pt}\small\begin{tabular}{lllrrr}\toprule
Optimizer & Feedback & Scoring & Linear & EMA & AR(2) \\\midrule
AdamW & FP32 & FP32 & 106.85 & 60.12 & 62.31 \\
AdamW & BF16 & FP32 & 106.85 & 1,550.85 & 1,980.32 \\
AdamW & FP32 & BF16 & 3,708.60 & 3,708.51 & 3,708.11 \\
AdamW & BF16 & BF16 & 3,708.60 & 4,816.68 & 3,232.67 \\
Controller & FP32 & FP32 & 82.47 & 53.95 & 54.88 \\
Controller & BF16 & FP32 & 82.47 & 1,297.72 & 1,601.03 \\
Controller & FP32 & BF16 & 3,133.45 & 3,133.79 & 3,133.59 \\
Controller & BF16 & BF16 & 3,133.45 & 4,031.12 & 2,700.76 \\
\bottomrule\end{tabular}\end{table}
\paragraph{Why can the correction go the wrong way?}
Suppose loss stays at 10 but we read 10, 9 and 10. The first step looks good and the second looks bad. One low reading enters both changes with opposite signs. Carrying the apparent improvement forward can make the next forecast worse. Rotating panels use different texts at the shared model state.

\textbf{How large is the penalty?} Assume independent, centered reading errors of variance $\sigma^2$, uncorrelated with clean forecast errors at every lag. Sharing readings between feedback and scoring cuts a stationary half-weight EMA's mean squared error gain by $4\sigma^2/3$. When Gaussian noise dominates, the ratio of corrected to uncorrected \emph{mean absolute error} approaches $\sqrt{5/3}$, a 29.1\% increase (Appendix~\ref{app:noise}).

\begin{figure}[!ht]\centering\includegraphics[width=\linewidth]{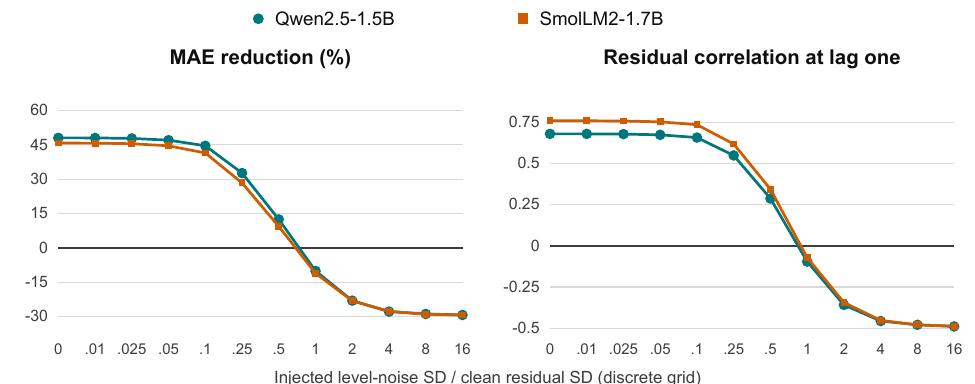}\caption{Gaussian noise added to FP32 readings in 28 earlier AG News runs, with 100 draws per run and level. Between half and one original residual standard deviation, EMA starts to hurt (left) and lag-one correlation turns negative (right). Tested levels are equally spaced on the axis.}\label{fig:noise}\end{figure}
We derived this limit after the earlier results. At the highest noise level, error rose about 29.3\% for both models (Figure~\ref{fig:noise}). Differencing independent noisy readings can reverse the gain. In the actual runs the gaps between BF16 and FP32 readings were correlated over time. The 29.1\% limit is an idealized benchmark.

\clearpage
\subsection{Why did direct curvature become more accurate?}\label{sec:rep}

In Study 2, we compared two ways to calculate slope and curvature on the same 45 runs. When we used the FP32 model that measured loss, both forecasts improved. The biggest change was in the direct curvature forecast. On a fixed panel, its MAE fell from 78.25 to 2.90 $\mu$nat/token (Table~\ref{tab:rep}). The last two columns show how much each forecast gained or lost from adding its own past errors.

\begin{table}[!htb]\centering
\caption{Each row evaluates the same 4,500 AdamW updates with FP32 feedback and scoring. The four central columns give MAE in $\mu$nat/token. The last two show how much adding EMA reduced each forecast's error (\%). A negative gain means the correction made the forecast worse.}\label{tab:rep}
\small\setlength{\tabcolsep}{4pt}
\begin{tabular}{llrrrrrr}\toprule
Derivatives & Monitor & Linear & HVP & Linear + EMA & HVP + EMA & Linear gain & HVP gain\\\midrule
Mixed & Fixed & 98.36 & 78.25 & 56.24 & \textbf{54.57} & 42.82 & 30.26\\
FP32 & Fixed & 46.54 & \textbf{2.90} & 11.86 & 3.17 & 74.51 & $-9.30$\\
Mixed & Rotating & 104.69 & 86.05 & 81.18 & \textbf{76.06} & 22.46 & 11.62\\
FP32 & Rotating & 48.40 & \textbf{3.15} & 19.12 & 3.46 & 60.50 & $-9.87$\\
\bottomrule\end{tabular}\end{table}

\paragraph{History still helped the linear forecast.}
With FP32 derivatives and rotating panels, EMA reduced linear MAE from 48.40 to 19.12 $\mu$nat/token and helped in 43 of 45 runs. The pooled gain was 60.50\%. By model, the gains were 70.98\% for Pythia, 63.07\% for Qwen and 15.95\% for SmolLM2.

The average of the 45 individual percentage gains was 49.79\% (median 55.71\%). Pooling gives more influence to runs with larger initial errors. Pythia alone contributed 71.61\% of the absolute saving.

The baseline also changes how a percentage reads. On fixed panels, matching the derivatives raised the relative gain from 42.82\% to 74.51\%, even as the absolute saving fell from 42.12 to 34.68 $\mu$nat/token.

\paragraph{Direct curvature became the better forecast.}
On fixed panels, linear plus EMA beat mixed-precision HVP in all 45 runs. Matched HVP beat linear plus EMA in all 45 runs under both schedules. We had expected EMA to improve matched HVP on fixed panels. Instead, it raised error by 9.30\%. Under rotation the 9.87\% increase amounted to 0.31 $\mu$nat/token. Adding EMA to matched HVP hurt 40 of 45 runs under each schedule.

\paragraph{How much depended on repeated examples?}
Switching from a fixed panel to rotation reduced the absolute saving from correcting the linear forecast by 18.61 $\mu$nat/token with mixed derivatives and 5.39 with FP32 derivatives. The difference was 13.22 [9.40, 17.22] in a paired 95\% bootstrap over runs. Rotation also changes which examples we see. In a secondary test we alternated just the two fixed panels. Matched linear gains were 59.80\% and 60.68\% depending on which came first, down from 74.51\% with fixed monitoring.

\paragraph{Could another run supply the correction?}
We call runs with the same model and dataset but different seeds \emph{peers}. At each step we averaged the corrections of the other four seeds. With matched derivatives and rotation, using the run's own history in place of that offline average reduced MAE from 24.21 to 19.12 $\mu$nat/token and won in 34 of 45 runs. Resampling model--dataset groups gave an advantage of 5.09 [1.67, 8.90]. We test how widely this advantage holds in Section~\ref{sec:fresh}.

\paragraph{BF16 feedback and scoring still hurt.}
With BF16 feedback and scoring, adding EMA to the FP32 linear forecast raised MAE by 1,084.08 $\mu$nat/token on fixed panels and 566.25 under rotation. A shared reading can explain a penalty in our noise model. The rotating result shows that the penalty can also occur without a shared reading.

\clearpage
\subsection{What do past errors tell us about curvature?}\label{sec:past}
We have asked how well we can predict the \emph{change in loss}. Now we ask whether past errors predict the \emph{curvature term} that the linear forecast leaves out. The two questions differ because a forecast can miss for other reasons too (Appendix~\ref{app:history}). These exploratory checks reuse the same 45 runs.

\paragraph{Do recent errors deserve extra weight?}
With matched FP32 derivatives and rotating panels, an equal average of past errors reduced loss-change MAE by 29.68\%. EMA reduced it by 60.50\% and won in 41 of 45 runs against the equal average. Shuffling the errors within each run left a 13.11\% gain across 1,000 permutations. This offline test can move later observations ahead of earlier ones.

\paragraph{Would past curvature give the same correction?}
To isolate curvature, we subtracted the HVP calculation's own linear term from its second-order forecast. We averaged these past curvature terms with half-weight EMA and added the result to the next linear forecast.

\begin{table}[!htb]\centering
\caption{How much does each method reduce loss-change MAE (\%) relative to linear? The first three use only past observations. The last computes curvature for the current step. All rows use the same 45 runs with FP32 feedback and scoring.}\label{tab:hist}
\small\setlength{\tabcolsep}{6pt}
\begin{tabular}{llrrrr}\toprule
& & Mean of all & EMA of & EMA of past & Current\\
Derivatives & Monitor & past errors & past errors & curvature terms & HVP\\\midrule
Mixed & Fixed    & 19.60 & 42.82 & 18.88 & 20.45\\
FP32  & Fixed    & 31.43 & 74.51 & 73.74 & 93.77\\
Mixed & Rotating & 14.34 & 22.46 & 13.70 & 17.80\\
FP32  & Rotating & 29.68 & 60.50 & 60.18 & 93.50\\
\bottomrule\end{tabular}
\end{table}

With FP32 derivatives and rotation, the two corrections gave similar MAEs, 19.12 using past errors and 19.27 using past curvature. Past curvature won 23 of 45 runs. The absolute gap between the corrections averaged 2.08 $\mu$nat/token. Their gains differed more with mixed derivatives (Table~\ref{tab:hist}).

\paragraph{Can we predict curvature itself?}
Here the target is the current HVP's quadratic term. The simplest forecast assigns it zero, just as a linear forecast does. With matched FP32 derivatives and rotation, using the EMA of past errors reduced MAE from 47.90 to 18.77 $\mu$nat/token. The pooled gain was \textbf{60.81\%}. The mean gain across runs was 50.47\%, and Pythia contributed 71.50\% of the absolute saving.

\paragraph{Would one or two errors suffice?}
EMA beat the last error alone in 41 of 45 runs (12.36\% gain). Over steps 51--100, with earlier history retained, it won in \textbf{all 45 runs} (15.97\%). Over all 100 steps it beat the mean of the last two errors by 2.05\%, but the interval for absolute savings includes zero (Table~\ref{tab:short}).

\paragraph{How well did peers predict curvature?}
We again compared each run with the mean forecast of its four peers at the same step. Using the run's own history reduced curvature MAE by \textbf{21.60\%} with EMA and \textbf{20.83\%} with the two-error mean. Both rules favored the run's own history in 34 of 45 runs (Table~\ref{tab:size}).

\paragraph{Could update size explain the gain?}
For the same direction and Hessian, doubling the step quadruples the curvature term. We divided each past error by its squared step length before averaging, then multiplied by the current run's squared step length. The advantage persisted with EMA (\textbf{17.52\%}, 33 of 45 runs) and the two-error mean (\textbf{16.74\%}, 32 of 45).

\paragraph{Where did the gain disappear?}
Removing Pythia left an unadjusted EMA gain of 19.66\%, largely due to GSM8K (Table~\ref{tab:subsets}). Removing GSM8K as well left 20 runs on AG News and IMDb. On these runs, using each run's own history \emph{increased} adjusted MAE by 5.05\% with EMA and 6.52\% with the two-error mean. Both intervals include zero (Table~\ref{tab:size}).

\paragraph{How large were the loss forecast errors?}
Returning to loss change, the average magnitude was 2,168.89 $\mu$nat/token. Forecast error fell from 2.23\% of this amount with the linear rule to 0.88\% with history and 0.15\% with current curvature.

\clearpage
\section{Does a smaller error mean a better warning?}\label{sec:early}
Our example predicts a drop of 9 before correction and 5 afterward. Both forecasts predict a drop, so neither would trigger a warning. Does a more accurate forecast catch more actual increases? We first checked this in the earlier development experiments, separate from the 195 study runs.

EMA helped in all 28 initial AG News runs and all 16 continuations over steps 101--300. Its failure when the controller barely moved led us to test the rule for skipping corrections (Appendix~\ref{app:early}).

\subsection{How we counted warnings}
All 11 initial increases were too small to pass our magnitude screen. To observe larger changes, we tested three AG News Business seeds per model at $0.5$, $1$, $2$, $4$ and $8$ times the usual learning rate. Six runs at the usual rate overlap the initial study.

A forecast triggered a warning whenever it predicted a rise. After observing the outcomes, we screened out very small changes. To qualify, a change had to be at least as large in magnitude as both the spacing between adjacent FP32 values at the median loss and the tenth percentile of nonzero change magnitudes in that run.

Each model had 111 rises. The screen retained 81 for Qwen and 85 for SmolLM2. All occurred at twice the usual learning rate or higher.

\begin{table}[!htb]\centering\caption{Warnings on steps that passed the retrospective screen. A hit is a correctly predicted rise. Recall is the percentage of actual rises caught. A false alarm is a predicted rise when loss did not increase.}\label{tab:alerts}\setlength{\tabcolsep}{4pt}\small\begin{tabular}{llrrrr}\toprule
Model & Forecast & Caught & False alarms & Missed & Recall \\\midrule
Qwen & Linear & 68 & 2 & 13 & 84.0\% \\
Qwen & HVP & 79 & 4 & 2 & 97.5\% \\
Qwen & Scaled two-step & 81 & 10 & 0 & 100.0\% \\
Qwen & EMA (0.50) & 75 & 6 & 6 & 92.6\% \\
SmolLM2 & Linear & 49 & 5 & 36 & 57.6\% \\
SmolLM2 & HVP & 57 & 8 & 28 & 67.1\% \\
SmolLM2 & Scaled two-step & 74 & 13 & 11 & 87.1\% \\
SmolLM2 & EMA (0.50) & 73 & 11 & 12 & 85.9\% \\
\bottomrule\end{tabular}\end{table}
\subsection{How to read the trade-off}

Consider Qwen first. HVP caught 79 of the 81 rises and raised four false alarms. The scaled two-step rule caught all 81 but raised ten false alarms. Catching the last two rises therefore cost six more false alarms. HVP also missed fewer rises and raised fewer false alarms than EMA, even though EMA had the lower MAE in the original AG News runs (Table~\ref{tab:alerts}).

On SmolLM2, EMA cut misses from 36 to 12 but added six false alarms. A false alarm could prompt an extra measurement or lead someone to discard a useful update. We only counted warnings. We never acted on them.

\paragraph{Why repeat the test on fresh examples?} The development test deliberately varied the learning rate to produce more rises. It cannot tell us how often warnings would occur at the usual rate on new text. Section~\ref{sec:warnings} reports both the full set of steps and the subset that passed the same retrospective screen.

\clearpage
\section{Can history help when every step uses new examples?}\label{sec:fresh}
In Study 2, the same examples returned every eight steps. Could that repetition explain why the correction worked? In Study 3, we measured loss on eight new blocks of text before and after each update, then retired those blocks. We carried the errors forward without reusing the text.

\subsection{Two comparisons answer different questions}
We tested Qwen and SmolLM2 on WikiText-103 paragraphs \citep{wikiFresh}, CodeSearchNet Python functions \citep{codeFresh} and arXiv abstracts \citep{scienceFresh}. Five seeds per model and domain gave 30 new AdamW runs. We used matched FP32 derivatives and separate training and monitoring streams for each seed.

\textbf{Does history help?} Can earlier errors predict the curvature term better than zero? Can they improve the linear forecast of loss change?

\textbf{Does it matter whose history we use?} We compared each run's EMA with the mean forecast of its four peers at the same step. We repeated this comparison after adjusting both sides for step size (Appendix~\ref{app:size}).

Before training we chose the two peer comparisons as our primary tests. To pass the one-sided sign tests with Holm correction, a run's own history had to win in all six model--domain combinations. Shared models or domains can make these signs dependent. Tests against zero, the last error and the linear forecast formed a separate secondary family (Appendix~\ref{app:fresh}).

\begin{figure}[!htb]\centering
\includegraphics[width=.99\linewidth]{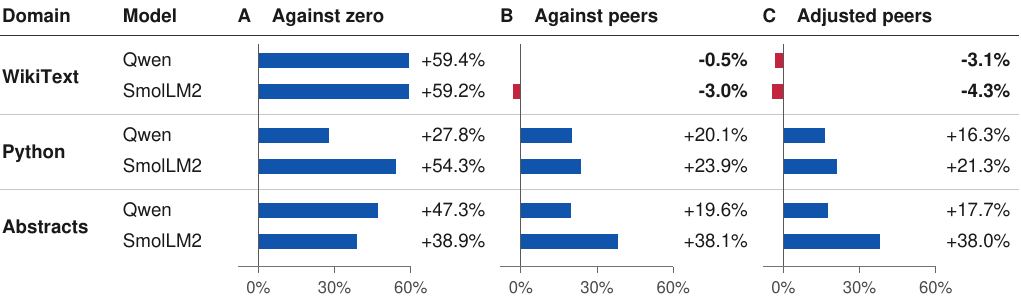}
\caption{Bars show the percentage reduction in curvature MAE over five runs. Blue favors the run's own EMA. Red favors the alternative. Read across WikiText from zero curvature (A) to peers (B) and peers after step-size adjustment (C). History helps both models, but their peers do slightly better.}\label{fig:fresh}
\end{figure}

\subsection{The best source of past errors depended on the domain}
\textbf{Primary tests.} Using the same run's errors reduced pooled curvature MAE by 29.18\% against the peer mean and by 28.11\% after step-size adjustment. Both favored the same run in four of six model--domain combinations. Peers did better on WikiText (Figure~\ref{fig:fresh}). Neither comparison passed the planned consistency test (adjusted $p=0.6875$ each). Abstracts accounted for 90.44\% of the net adjusted saving.

\textbf{Secondary tests.} With EMA, the linear forecast missed by 25.34 instead of 42.16 $\mu$nat/token on average (39.89\% less). For curvature, EMA reduced error by 42.45\% compared with predicting zero. Both gains held in all 30 runs (adjusted $p=0.046875$ each). EMA beat the last error on curvature in 23 runs, yet raised pooled MAE by 5.21\%. Losses on SmolLM2 abstracts outweighed gains elsewhere.

\textbf{Did the gain last?} In an exploratory split, EMA reduced linear forecast error by 43.75\% over steps 1--50 (30 of 30 runs) and by 35.70\% over steps 51--100 (29 of 30). We kept the history across step 50.

\textbf{What if we measure curvature directly?} HVP beat both linear and linear plus EMA in all 30 runs. Adding EMA to HVP helped seven runs but raised pooled loss-change MAE from 3.62 to 3.88 $\mu$nat/token.
\clearpage
\subsection{How sensitive are the results to the choice of comparison?}\label{sec:robust}
We chose the EMA weight of 0.50 before the fresh runs because it had helped in all 28 development runs (Appendix~\ref{app:early}). We used it across domains. The following checks are exploratory.

\paragraph{Could one unusual peer explain the result?}
To limit the influence of extreme forecasts, we sorted the four peer forecasts and averaged the middle two. For the adjusted comparison we took this median before multiplying by the current run's squared step length.

Using a run's own history reduced curvature MAE by 25.79\% against the peer median (22 of 30 runs). After adjustment, MAE fell from 32.17 to 23.88 $\mu$nat/token, a 25.77\% gain (23 of 30 runs). The adjusted gain was 30.23\% on abstracts and 10.55\% on Python. On WikiText, error rose by 2.65\% (Appendix~\ref{app:transfer}.1).

\begin{table}[!htb]\centering
\caption{MAE on fresh panels ($\mu$nat/token). Read down a column to compare methods for the same target. The first row predicts zero curvature and uses the linear forecast for loss change. Current HVP defines the curvature target, hence the dash. Both peer medians are exploratory.}\label{tab:baselines}
\small\setlength{\tabcolsep}{4pt}
\begin{tabular}{lrr@{\hspace{16pt}}lrr}\toprule
History or rule & Curvature & Loss & History or rule & Curvature & Loss \\\midrule
No correction & 41.88 & 42.16 & AR(1) & 24.15 & 25.26 \\
Last error & 22.91 & 24.10 & AR(2) & 23.82 & 24.52 \\
Mean of last 2 & 23.78 & 25.17 & Recursive least squares & 23.88 & 24.96 \\
Mean of last 4 & 27.66 & 28.96 & Kalman filter & 27.12 & 28.14 \\
Mean of last 8 & 32.15 & 33.16 & Peer mean & 34.03 & 34.28 \\
All past errors & 36.11 & 36.66 & Adjusted peer mean & 33.22 & 33.49 \\
EMA 0.25 & 27.82 & 28.80 & Peer median & 32.48 & 32.76 \\
EMA 0.50 & 24.10 & 25.34 & Adjusted peer median & 32.17 & 32.48 \\
EMA 0.75 & 22.55 & 23.87 & Current HVP & --- & 3.62 \\
Adjusted EMA 0.50 & 23.88 & 25.15 & HVP + EMA 0.50 & --- & 3.88 \\
EMA of past curvature & 25.22 & 26.55 &  & &  \\
\bottomrule\end{tabular}\end{table}

\paragraph{Should the newest error get more weight?}
Raising the weight from 0.50 to 0.75 cut pooled MAE by 6.45\% for curvature and 5.82\% for loss change, but helped only 10 of 30 runs on each target (Table~\ref{tab:baselines}). SmolLM2 abstracts drove the curvature gain. The last error alone also beat half-weight EMA on both pooled measures.

\textbf{Does order matter?} In time order, half-weight EMA reduced linear forecast error by 39.89\%. Shuffling errors within ten-step blocks left a 21.43\% average gain. Shuffling all 100 errors within each run \emph{increased} error by 18.61\% on average. Both shuffles preserved each run's mean error (Appendix~\ref{app:freshorder}).

\subsection{How many loss increases did the forecasts catch?}\label{sec:warnings}
The average absolute loss change was 1,933.38 $\mu$nat/token. EMA 0.50 reduced forecast error from 2.18\% of this amount to 1.31\%. We flagged every predicted rise, then applied the screen in Section~5.1 retrospectively.

\begin{table}[!htb]\centering
\caption{Warnings before and after screening. The screen retained 2,700 of 3,000 steps. A false alarm means the forecast predicted an increase but loss stayed flat or fell.}\label{tab:warnings}
\small\setlength{\tabcolsep}{5pt}
\begin{tabular}{lrrrrrrr}\toprule
&\multicolumn{4}{c}{All steps (130 rises)} &\multicolumn{3}{c}{Screened steps (74 rises)}\\
\cmidrule(lr){2-5}\cmidrule(lr){6-8}
Forecast & Caught & Missed & False alarms & Recall & Caught & Missed & False alarms\\\midrule
Linear & 116 & 14 & 0 & 89.2\% & 74 & 0 & 0 \\
Linear + EMA 0.50 & 127 & 3 & 4 & 97.7\% & 74 & 0 & 0 \\
Linear + EMA 0.75 & 127 & 3 & 2 & 97.7\% & 74 & 0 & 0 \\
Current HVP & 129 & 1 & 1 & 99.2\% & 74 & 0 & 0 \\
\bottomrule\end{tabular}\end{table}

Of 130 rises, 91 occurred on Python and 39 on abstracts. WikiText had none, so recall there is undefined (Table~\ref{tab:freshdomains}). EMA 0.50 cut misses from 14 to three at the cost of four false alarms. All four rules caught all 74 screened rises. The screen requires the observed outcome, so we cannot use it to decide whether to take the step.
\clearpage
\subsection{How much of the gain comes from the stage of training?}\label{sec:stage}

Early updates might produce larger errors than later ones. In that case, two neighboring errors could look alike simply because both came early in training. Shuffling all the errors would erase that pattern. We used the same 30 runs to ask what survives after we remove a trend.

\paragraph{First remove a smooth trend.}
For each run, we fitted a straight line to its 100 signed errors and subtracted the fitted value at each step. We then asked whether the remaining errors could help predict one another. We repeated the calculation with a quadratic curve, which allows the trend to bend. In both cases we compared the moving average with predicting zero for the remaining error.

\begin{figure}[!htb]\centering
\includegraphics[width=\linewidth]{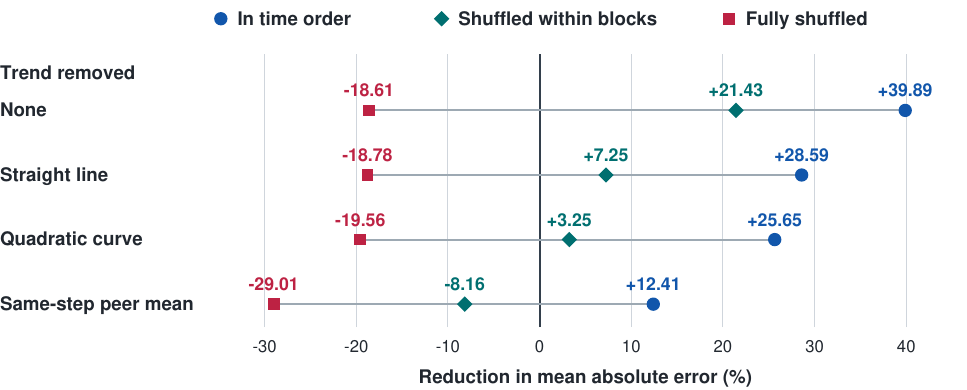}
\caption{How much does the order of the errors matter? Read each row from the blue circle to the teal diamond and red square. Positive values mean that past errors help. Each row uses its own baseline after removing the indicated pattern. Shuffled values average 1,000 draws. Only the first row in time order uses information available before each update.}\label{fig:order54}
\end{figure}

The gain was 28.59\% after removing a straight line and 25.65\% after removing a quadratic curve. With the curve removed, shuffling within ten-step blocks left a 3.25\% gain. A full shuffle increased error by 19.56\% (Figure~\ref{fig:order54}). Neither fitted curve fully explains why the errors were more predictable in their original order.

\paragraph{Then remove a pattern shared across runs.}
As a separate check, we subtracted the average error of the four other seeds at the same step. This allows the shared pattern to vary freely from step to step. The remaining gain was 12.41\% overall. The correction helped in 17 of 30 runs, including all ten on abstracts and none on WikiText. The pooled result hides this difference.

\paragraph{What can we infer?}
These are exploratory, offline comparisons. The curve fits use later observations, and the peer calculation uses other runs' current outcomes. We cannot use these numbers as estimates of live accuracy or subtract them from 39.89\% to apportion the original gain. Appendix~\ref{app:detrend} reports the baselines and the results by domain.

\subsection{Which forecast should we compare against?}

Using just the last error reduced pooled loss-change MAE by 42.83\%, compared with 39.89\% for half-weight EMA. How could EMA still win in 23 of 30 runs? Each win counts once, regardless of its size. When we add up the absolute errors, EMA's larger misses on abstracts outweigh its gains on WikiText and Python (Table~\ref{tab:domains54}).

How close did the correction come to measuring curvature directly? Of the reduction in MAE that HVP achieved over the linear forecast, EMA achieved 43.64\%. We calculated this ratio from unrounded errors. It measures forecast accuracy and tells us nothing about training time.

\clearpage
\subsection{Can past errors predict deviations in curvature?}\label{sec:two55}

A forecast based on the slope can miss because the slope changes during the step. If recent errors tell us about that change, they should also help us predict the curvature term itself. We tested this idea on the same 30 fresh runs in an exploratory analysis.

\paragraph{One prediction, two targets.}
For each run, we fitted two quadratic curves, one to the linear forecast errors and one to the curvature terms. We then asked two questions. If the last few errors were above their curve, would the next error also be above it? Would the next curvature term be above \emph{its own} curve? We used the same half-weight EMA of earlier error deviations to answer both questions.

\begin{figure}[!htbp]\centering
\includegraphics[width=\linewidth]{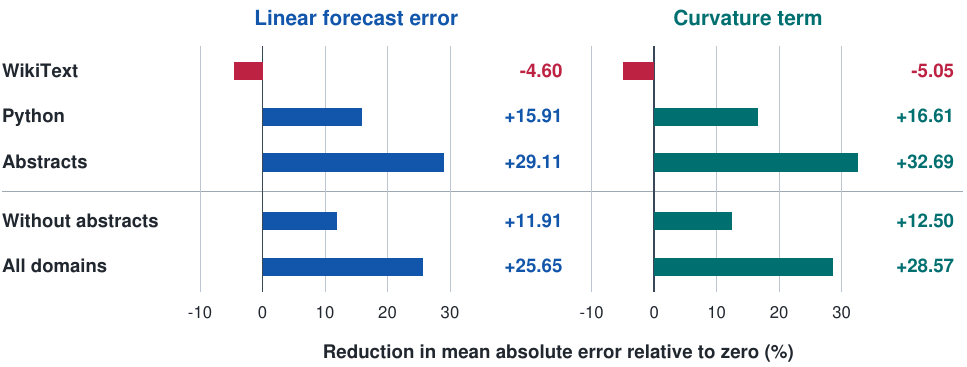}
\caption{How well did past errors predict deviations from a quadratic trend? A positive value means that the moving average beat predicting zero deviation. Red bars show where it did worse. The first three rows each cover ten runs. The last two pool observations across domains. Both curves use complete runs.}\label{fig:both55}
\end{figure}

\paragraph{The pattern depended on the text.}
The moving average reduced MAE by 25.65\% for deviations in forecast error and 28.57\% for deviations in curvature. It helped on Python and abstracts. On WikiText it improved the original forecasts in all ten runs, but it increased error on both detrended targets on average (Figure~\ref{fig:both55}). The targets overlap because curvature accounts for much of the linear error when HVP is accurate (Appendix~\ref{app:history}).

\paragraph{How much do abstracts matter?}
The ten runs on abstracts accounted for 90.67\% of the total error reduction after we removed the trend from the linear errors. Without abstracts, the gains fell to 11.91\% for forecast errors and 12.50\% for curvature. Each comparison favored the correction in 12 of the remaining 20 runs.

\subsection{What if we only know the past?}\label{sec:past55}

Fitting a curve to all 100 steps uses observations from the future. To see what we could have forecast at the time, we started with 20 completed steps. Before each subsequent update, we fitted a quadratic curve to the errors so far and extended it one step ahead. We added this projected error to the linear forecast. Then we tested whether adding a moving average of earlier deviations from that curve helped.

Across steps 21--100, adding the average reduced loss-change MAE from 44.64 to 31.68 $\mu$nat/token, a 29.04\% gain over the curve alone. It helped in 26 of 30 runs. Two simpler corrections did better overall. Ordinary EMA gave 28.76 and the last error alone gave 27.61 (Table~\ref{tab:past55}).

Recent errors helped us improve on the curve alone. Skipping the curve altogether worked even better. Here we scored the actual loss change, whereas Figure~\ref{fig:both55} scores deviations from a trend. Appendix~\ref{app:checks55} gives the calculations and alternative starting steps.

\clearpage
\section{What the results mean in practice}
\subsection{Useful history can be shared across runs}
On WikiText, past errors cut curvature MAE by about 59\% against zero for both models. Other seeds did slightly better, consistent with a shared training pattern.

Excluding abstracts, EMA improved all 20 linear forecasts (42.43\% pooled). The exploratory curvature gain over the adjusted peer median fell from 25.77\% to 7.73\%.

\paragraph{What did adjusting for step size accomplish?}
Dividing past errors by squared step length before smoothing changed own-history MAE from 24.10 to 23.88 after rescaling. The 25.77\% compares sources after adjustment. Training and monitoring streams varied together.

\subsection{When should we leave a forecast alone?}
\paragraph{When the optimizer barely moves.}
On inactive controller steps, corrections in the wrong direction cost 7.85 $\mu$nat/token. Corrections that went too far in the right direction cost 6.36. Helpful corrections saved only 0.07 (Appendix~\ref{app:decomp}). Skipping the correction on inactive steps reduced overall MAE by 3.96\%. AdamW has no corresponding switch.

\paragraph{When the score rewards noise.}
EMA and AR(2) both correct the linear forecast using earlier errors. EMA gives older errors progressively less weight according to a fixed rule. AR(2) uses only the last two errors and fits their weights from earlier observations. With BF16 feedback and scoring, AR(2) beat linear in 17 of 18 settings. FP32 scoring favored linear on AdamW (Table~\ref{tab:prec}).

In an exploratory analysis, we used four seeds to select the best of 30 rules under each scoring precision. We tested both choices on the fifth seed, keeping feedback in BF16 throughout. The BF16 choice won 87 of 90 comparisons under BF16 scoring. FP32 scoring reversed all 87. Three tied (Appendix~\ref{app:choice}).

On the Study~1 AdamW runs, BF16 scoring selected AR(2) and FP32 scoring selected direct curvature (HVP). Figure~\ref{fig:choice} compares these two rules in Study~2. Rescoring the same forecasts in FP32 reversed the ranking in all 45 runs with fixed examples and in only one run with rotating examples.

\setcounter{figure}{6}
\begin{figure}[!ht]\centering
\includegraphics[width=.94\linewidth]{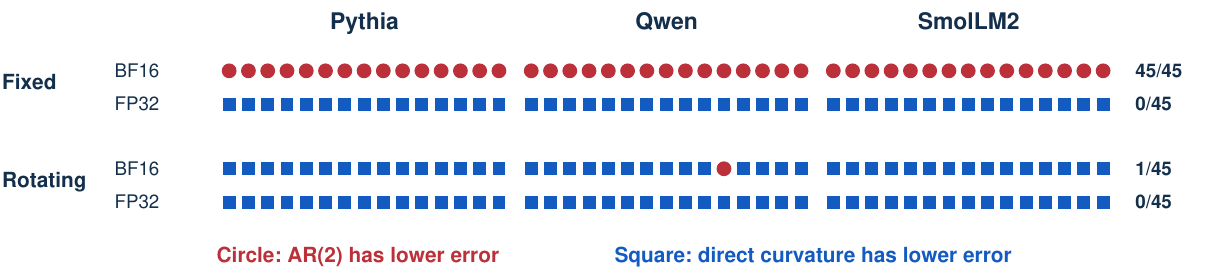}
\caption{Each column follows one Study~2 run. Read down within a schedule to see whether rescoring the same forecasts changes the winner. Counts at right give AR(2) wins.}\label{fig:choice}
\end{figure}
\setcounter{figure}{5}

\paragraph{When direct curvature is available.}
HVP beat linear plus EMA in all 45 matched rotating runs. On one earlier proposal per model, linear with FP32 feedback took 207 ms on Qwen and 202 ms on SmolLM2, versus 234 and 221 ms for HVP. These timings cannot establish a training speedup (Appendix~\ref{app:transfer}).

\newpage\subsection{How far can we generalize?}
We studied 100 steps of rank-4 LoRA on 1.4B--1.7B models with 64-token blocks and one nominal learning rate. Only AdamW had matched derivatives. Earlier checks of longer runs and other rates were limited. Generalization to longer runs, larger models or full fine-tuning remains open.

The gain fell from 60.50\% with rotation to 39.89\% with fresh examples. Domains and data streams also changed, so we cannot isolate reuse.

\section{Conclusion}
Past prediction errors can tell us how the loss curve bends during the next update. When consecutive steps share a loss reading, some of the noise in the next measured change can also become predictable. Either can improve a forecast's score. The challenge is to tell which source of predictability the forecast uses.

On fresh examples, we used direct measurements of curvature to show that past errors capture part of the change in slope that a linear forecast misses. Some of that information may come from training patterns shared across runs. We found no consistent advantage for a run's own history over that of its peers, and the value of recent errors after removing a trend varied across datasets.

A separate question is whether that information explains why one forecast beats another. In our exploratory comparison, changing only the precision used to score two forecasts could reverse their ranking. Reversals were common on fixed examples and rare when examples rotated. The contrast is consistent with predictable measurement noise, although changing the examples also changes the text being evaluated.

For a training monitor, fewer missed increases in loss may come at the cost of more false alarms. Whether acting on these warnings improves training remains open.

The central contribution of this study is to show that a forecast can capture genuine changes in the loss curve even when its advantage over a competing method depends on how loss is measured. To test whether that advantage holds, rescore the same predictions at higher precision and compare the methods again on fresh examples.

\section*{Reproducibility and responsible use}
The supplement contains forecasts, sampling records and code for all three studies. Appendix~\ref{app:replay54} maps each result to the corresponding replay and documents model, tokenizer and data revisions. The replay uses recorded observations and requires neither a GPU nor a download of model weights. A rise in monitor loss may have no downstream cost. Acting on a noisy warning could discard a useful update.

\clearpage
\appendix
\section{How to reproduce the training comparisons}\label{app:design}
\subsection{How the controller chooses a step}
\textbf{Direction and size.} The controller uses bias-corrected Adam moments with coefficients 0.9 and 0.999 and denominator offset $10^{-8}$. The nominal learning rate is 0.00015 and weight decay is 0.01. The Adam direction and the current gradient divided by the same denominator define a plane. The controller can turn up to 45 degrees from the Adam direction toward that scaled gradient. The step combines fixed weight decay with a variable component whose coefficient norm $s$ is at most one. The controller can set an infeasible proposal to zero.

\textbf{Curvature estimate.} Every ten steps the controller compares the change in parameters $u$ with the change in monitor gradient $v$. It keeps up to four pairs with positive inner product. Each contributes a row equal to $v$ divided by the square root of that inner product. Summing the row outer products with geometric discount 0.8 gives a low-rank estimate of curvature for the quadratic correction in the search plane.

\textbf{Reference loss.} The controller uses an isotropic curvature bound to choose an angle, then refines the step length along it. A linearized constraint distributes 90\% of the remaining $\log(1.01)$ budget over the steps until the next refresh. If the budget is exceeded, the constraint requests recovery. This approximation gives no guarantee on the separate retention set. The HVP forecast evaluated in the paper never enters this decision.

\subsection{Data selection and numerical checks}
We kept training and monitoring records separate. For AG News we shuffled training examples from the first three labels within each seed. The fourth label supplied reference and retention examples. We balanced IMDb sentiment, excluded previously used record IDs and checked for repeated ten-word spans. Pretraining overlap remains possible. For Pythia we added separate low-rank query and value branches to each head's fused projection, leaving the key output unchanged.

PyTorch AdamW used one FP32 parameter vector with fused and foreach execution disabled. We calculated the proposal on detached values and verified that it matched the optimizer step in all 4,500 decisions. Across 12,000 updates, 30 methods produced 360,000 forecasts per feedback precision. Replaying a forecast with different arithmetic leaves the number of training runs unchanged.

\subsection{How we measured uncertainty}
We resampled paired runs 10,000 times for percentile intervals. The two-sided exact sign tests exclude ties. After Holm correction across the six comparisons \citep{holm}, the adjusted $p$-values in Table~\ref{tab:tests} row order were $3.41\times10^{-13}$, $3.46\times10^{-9}$, $1.69\times10^{-8}$, $1.91\times10^{-6}$, $4.55\times10^{-12}$ and $1.12\times10^{-4}$. The tests assume independent win and loss signs across runs. Shared panels, seeds and model revisions can weaken that assumption.

We also resampled whole seed groups. The intervals were [42.35, 50.42] for AdamW EMA versus linear and [1.39, 2.96] for controller gated versus ordinary EMA, in the units of Table~\ref{tab:tests}. With just five seed groups, the estimated differences are more informative than broad claims of statistical significance.

\clearpage

\section{How the forecasts work}\label{app:methods}
\textbf{What we predict.} Let $\theta_t$ be the adapter parameters before step $t$ and $d_t$ the amount the optimizer proposes to subtract, including decoupled weight decay. Loss $L_p$ is the mean negative log-likelihood per target token in nats at scoring precision $p$. We use the parameters actually stored after the FP32 write. A positive $y_t^{(p)}$ means loss rose.
\begin{equation}y_t^{(p)}=L_p(\theta_{t+1})-L_p(\theta_t),\qquad \theta_{t+1}=\operatorname{round}_{32}(\theta_t-d_t).\end{equation}
\textbf{Two starting forecasts.} The linear forecast $b_t$ uses the monitor gradient $g_t$. To compute the second-order forecast $h_t$, we build a separate graph that allows higher derivatives. It gives gradient $\widetilde g_t$ and monitor Hessian $H_t$ with respect to the adapters. Both calculations hold $d_t$ fixed. Under AdamW the linear term in the second graph had MAE 106.91, close to the independent linear forecast's 106.85 $\mu$nat/token.
\begin{equation}b_t=-g_t^\top d_t,\qquad h_t=-\widetilde{g}_t^\top d_t+\tfrac12 d_t^\top H_t d_t.\end{equation}
\textbf{Which errors are available?} For either base forecast $f_t$, feedback precision $q$ determines the observed error $r_t$. We start with $m_0=0$ and set $m_1=r_1$. The primary tests use $\alpha=0.50$. The forecast at step $t$ uses $m_{t-1}$ because $r_t$ becomes available only after the step.
\begin{equation}r_t=y_t^{(q)}-f_t,\quad m_t=\alpha r_t+(1-\alpha)m_{t-1}\ (t>1),\quad \widehat y_t=f_t+m_{t-1}.\end{equation}
\textbf{When to skip a correction.} The optimizer knows its adaptive scale $s_t$ before it takes the step. Gated EMA adds the correction only when this scale is positive. We start a fresh history for each run and keep it across step 100 when we extend a run.
\begin{equation}\widehat y_t=b_t+\mathbf{1}\{s_t>0\}\,m_{t-1}.\end{equation}
\subsection{The original 22 forecasting methods}
\begin{table}[!htbp]\centering\caption{Percentage gain over the linear forecast in the initial AG News window, with FP32 feedback and scoring. Read each half separately. Q denotes Qwen and S denotes SmolLM2.}\setlength{\tabcolsep}{4pt}\small\begin{tabular}{lrrlrr}\toprule
Method & Q & S & Method & Q & S \\\midrule
Linear & 0.00 & 0.00 & EMA .50 & 48.03 & 45.76 \\
HVP & 27.54 & 1.20 & EMA .75 & 47.48 & 48.28 \\
Scaled 2 & 44.10 & 45.53 & EMA .90 & 45.81 & 47.88 \\
Scaled 8 & 35.54 & 23.58 & AR(1) & 36.18 & 45.36 \\
HVP scaled 2 & 46.97 & 46.22 & AR(2) & 41.63 & 46.03 \\
HVP scaled 8 & 44.86 & 24.50 & Kalman & 43.69 & 37.47 \\
Last error & 44.17 & 46.94 & Recursive LS & 37.90 & 45.88 \\
Mean 2 & 47.31 & 45.53 & Random past & 2.94 & $-$7.56 \\
Mean 8 & 35.80 & 26.48 & HVP EMA .50 & 52.22 & 46.51 \\
EMA .10 & 32.13 & 19.66 & Last change & $-$349.10 & $-$61.50 \\
EMA .25 & 42.73 & 35.75 & Zero change & $-$5,837.37 & $-$2,654.70 \\
\bottomrule\end{tabular}\end{table}
\textbf{Scaling and sampling.} Within the last two or eight steps we keep only scales above 0.01. We divide each eligible error by its squared scale, take the median and multiply by the current squared scale. An empty window gives zero correction. The random control samples one earlier error uniformly with a fixed seed. The offline shuffles in Section~\ref{sec:order} can also use future errors.
\textbf{Fitted rules.} Autoregressions use one or two lags, no intercept and an initial ridge penalty of 0.00000001. Recursive least squares uses one lag and forgetting factor 0.98. Prediction coefficients have absolute sum at most one. The scalar Kalman model follows a random walk with initial variance 1, process variance 0.1 and observation variance 1. We kept these settings fixed across runs.
\clearpage

\section{Why one noisy reading can affect two steps}\label{app:noise}
\textbf{From loss readings to changes.} Let $e_t$ be measured loss minus reference loss at step $t$. The error in a loss \emph{change}, $n_t$, is the difference of two reading errors. If we use the same base forecast, the measured residual $x_t$ equals the reference residual $r_t$ plus this difference.
\begin{equation}n_t=e_{t+1}-e_t,\qquad x_t=r_t+n_t.\end{equation}
For weakly stationary reading errors with autocovariance $C(k)$, expanding the covariance of two differences gives
\begin{equation}\gamma_n(k)=2C(k)-C(k-1)-C(k+1).\end{equation}
Independent reading errors with variance $\sigma^2$ produce change errors with variance $2\sigma^2$. Adjacent changes share one reading with opposite signs, giving covariance $-\sigma^2$. Assume also that reading errors are uncorrelated with the reference residual at all lags. Write $R=\mathrm{Var}(r_t)/(2\sigma^2)$. For stationary residuals, the correlation between successive measured errors is
\begin{equation}\rho_x(1)=\frac{R\rho_r(1)-1/2}{R+1}.\end{equation}
\textbf{Check against the data.} In the initial AG News runs, successive FP32 residuals had correlations of 0.680 for Qwen and 0.760 for SmolLM2. With BF16 they fell to $-$0.484 and $-$0.462. The differences between successive reading errors explain nearly all BF16 residual variance and had similar correlations ($-$0.484 and $-$0.458). The reading errors themselves had correlations of 0.193 and 0.525. Independence is therefore an approximation.
\textbf{When does the gain disappear?} For a correction $c_t$ based only on past measured residuals, the expected squared error falls by $2\mathbb E[x_tc_t]-\mathbb E[c_t^2]$. Let $G_0$ be this gain for a stationary EMA with weight $0<\alpha\leq 1$ on clean residuals. Under the independent reading-error assumptions, noise reduces the gain to
\begin{equation}\label{eq:penalty}G=G_0-\frac{4\alpha\sigma^2}{2-\alpha}.\end{equation}
To see why, isolate the part of the preceding average that comes from measurement errors alone.
\begin{equation}c_t^{(n)}=\alpha e_t-\alpha^2\sum_{j=1}^{\infty} (1-\alpha)^{j-1}e_{t-j}.\end{equation}
Summing squared coefficients gives variance $2\alpha^2\sigma^2/(2-\alpha)$. Only $e_t$ also enters $n_t$, and it enters with the opposite sign. The covariance is therefore $-\alpha\sigma^2$. Twice the covariance minus the variance gives the change in gain in~\eqref{eq:penalty}. The penalty is twice as large as for independent noise added directly to changes at the same change variance.

\paragraph{What if we score against a clean reference?}
For $\alpha=0.50$, equation~\eqref{eq:penalty} gives a threshold of $4\sigma^2/3$. The clean mean squared error gain must exceed this for EMA to help when feedback and scoring share noisy readings. Scoring against the clean reference removes the covariance term. Only the variance of the noisy correction remains, so the penalty falls to $\sigma^2/3$. These thresholds concern squared error under our assumptions. They give no MAE cutoff for real BF16 runs.

\paragraph{From squared error to absolute error.}
When independent centered Gaussian reading noise dominates, MAE is proportional to the standard deviation. Adding the penalty to the raw noise variance gives the limiting ratio
\begin{equation}\frac{\mathrm{MAE}_{\rm EMA}}{\mathrm{MAE}_{\rm raw}}\longrightarrow\sqrt{1+\frac{2\alpha}{2-\alpha}}=\sqrt{5/3}\quad(\alpha=0.50).\end{equation}
The implied 29.1\% increase is a post hoc benchmark. A finite history starting with the first residual can differ from this stationary limit.
\textbf{Simulation check.} We expressed the injected standard deviation as a multiple of each run's clean residual standard deviation. At a ratio of one, squared-error gains were $-21.38\%$ for Qwen and $-20.85\%$ for SmolLM2. The stationary predictions were $-20.78\%$ and $-20.13\%$. At 16, both MAE penalties reached about 29.3\%, and lag-one correlations approached $-0.490$ and $-0.488$. Adding independent noise directly to changes still hurt accuracy even though the correlations were near zero ($-0.014$ and $-0.009$).
\clearpage
\section{Comparing all 30 forecasting rules}\label{app:all}
Table~\ref{tab:all} uses the pooled FP32 gain from Table~\ref{tab:activity}. We kept the original 22 rules and added eight to test whether knowing the size or activity of the proposed step helps. Several rules coincide for AdamW because its scale is always one.
\begin{table}[!htbp]\centering\caption{Gains (\%) over the linear forecast in 45 runs per optimizer. A denotes AdamW and C the controller. Only the six comparisons in Table~\ref{tab:tests} were primary.}\label{tab:all}\setlength{\tabcolsep}{4pt}\small\begin{tabular}{lrrlrr}\toprule
Method & A & C & Method & A & C \\\midrule
M01   Linear & 0.00 & 0.00 & M16   AR(2) & 41.69 & 33.46 \\
M02   HVP & 22.01 & 14.76 & M17   Kalman & 41.19 & 31.97 \\
M03   Scaled 2 & 41.85 & 31.53 & M18   Recursive LS & 40.63 & 33.64 \\
M04   Scaled 8 & 33.71 & 24.91 & M19   Random past & $-$7.92 & $-$19.03 \\
M05   HVP scaled 2 & 43.40 & 32.92 & M20   HVP EMA .50 & 45.56 & 36.73 \\
M06   HVP scaled 8 & 37.90 & 28.70 & M21   Last change & $-$206.30 & $-$226.47 \\
M07   Last error & 38.54 & 28.66 & M22   Zero change & $-$2149.98 & $-$1926.94 \\
M08   Mean 2 & 41.85 & 32.11 & M23   Gated EMA & 43.74 & 37.17 \\
M09   Mean 8 & 34.79 & 25.00 & M24   Reset EMA & 43.74 & 36.79 \\
M10   EMA .10 & 30.86 & 21.19 & M25   Scale EMA & 43.74 & 37.72 \\
M11   EMA .25 & 40.29 & 31.01 & M26   Scale squared & 43.74 & 37.79 \\
M12   EMA .50 & 43.74 & 34.58 & M27   Gated HVP EMA & 45.56 & 38.88 \\
M13   EMA .75 & 42.43 & 33.15 & M28   Norm ratio & 43.59 & 37.88 \\
M14   EMA .90 & 40.44 & 30.86 & M29   Active history & 43.74 & 36.97 \\
M15   AR(1) & 40.35 & 33.39 & M30   Per unit norm & 43.72 & 37.67 \\
\bottomrule\end{tabular}\end{table}
\subsection{How the eight additional rules use the proposed step}
\textbf{Use or skip the correction.} M23 uses EMA only when the adaptive scale is positive. M24 also clears the history after an inactive step. M29 both applies and updates the average only on active steps. M27 uses the same gate as M23 for HVP errors, leaving the HVP forecast untouched on inactive steps.

\textbf{Scale the correction.} M25 multiplies the correction by the current scale and M26 by its square.
\textbf{Use the length of the step.} M28 takes the norm of the proposed decrement after subtracting nominal weight decay. It multiplies EMA by the ratio of this norm to the median of up to ten earlier norms above 0.00000001. We clip the ratio to [0, 2] and use zero without eligible history. M30 clips each eligible residual per unit norm to [$-$1, 1], averages these values with EMA weight 0.50, multiplies by the current norm and clips the correction to [$-$0.1, 0.1] nats per token.
\textbf{Reading the supplement.} The identifier \texttt{v13} denotes the controller. For both optimizers M01 is the independent linear forecast. M02 includes its own linear term. M12 is ordinary EMA and M23 is gated EMA. Every method makes its prediction before adding the current outcome to its history.

\subsection{Which steps accounted for the difference?}\label{app:subsets}
We compared ordinary EMA with linear on subsets of the 45 main controller runs. For each subset we first averaged the reduction in absolute error within a run. We then gave equal weight to all runs containing at least one eligible step. All differences below are in $\mu$nat/token.

\textbf{Activity.} EMA saved 34.68 on active steps (42 runs) and added 44.93 on inactive steps (26 runs).

\textbf{Sudden changes in size.} Starting with the second step, we compared each action norm with its predecessor. A change was sharp if the norm more than doubled or fell below half its previous value. EMA added 32.88 after sharp changes (23 runs) and saved 32.57 on the remaining steps (45 runs). No AdamW step met this criterion. A run can contribute to both subsets. These comparisons describe associations and cannot isolate a causal effect of movement.

\clearpage

\section{Two ways a correction can make a forecast worse}\label{app:decomp}

Suppose the forecast misses by $+1$. Adding $+3$ moves in the right direction but goes too far. Adding $-1$ moves in the wrong direction. Both corrections leave an absolute error of 2. Distinguishing them helps explain why precision and activity matter.

\subsection{How we separate direction from size}
Let $r$ be the signed error of the base forecast and $c$ the correction applied before seeing $r$. The reduction in absolute error is
\begin{equation}
|r|-|r-c|=2\,\mathbf{1}\{rc>0\}\min(|r|,|c|)-|c|.
\end{equation}
If the signs differ, the entire correction adds to the error. If they agree, the correction helps as long as its magnitude is less than twice the size of the miss. Exactly twice leaves the absolute error unchanged. Anything larger hurts. If $r=0$, any nonzero correction hurts.

We applied this identity after the main comparisons. For ordinary EMA versus linear, we added up savings and separated costs into wrong direction, overshooting in the right direction and changing an already exact forecast. The last category contributed zero throughout. Dividing each sum by \emph{all} steps in its row gives the contribution to MAE. These quantities measure how much each kind of mistake cost.

\begin{table}[!htbp]\centering
\caption{Error saved or added by ordinary EMA relative to linear ($\mu$nat/token). This post hoc analysis uses the same precision for feedback and scoring. Net subtracts both costs from savings before rounding. The last two rows split the controller's FP32 result by activity.}\label{tab:decomp}
\setlength{\tabcolsep}{5pt}\small\begin{tabular}{llrrrrr}\toprule
Optimizer and steps & Precision & Steps & Saved & Wrong sign & Too large & Net \\\midrule
AdamW, all & FP32 & 4,500 & 59.85 & 7.71 & 5.41 & 46.73\\
AdamW, all & BF16 & 4,500 & 179.06 & 1,227.19 & 59.95 & $-1{,}108.08$\\
Controller, all & FP32 & 4,500 & 42.17 & 8.69 & 4.96 & 28.52\\
Controller, all & BF16 & 4,500 & 170.74 & 1,028.55 & 39.86 & $-897.66$\\
\midrule
Controller, active & FP32 & 3,820 & 49.66 & 8.84 & 4.71 & 36.11\\
Controller, inactive & FP32 & 680 & 0.07 & 7.85 & 6.36 & $-14.13$\\
\bottomrule\end{tabular}\end{table}

\subsection{Why precision and activity have different effects}
\textbf{Direction.} On AdamW with BF16 readings, wrong-direction corrections account for $1{,}227.19/(1{,}227.19+59.95)$, or about 95\% of added error. This share measures the size of the penalty. It says nothing about how often a forecast predicted the wrong direction of loss change.

\textbf{Activity.} With FP32 readings, gating leaves all 3,820 active controller forecasts alone and removes the net penalty on the 680 inactive steps. The overall saving is $(680/4{,}500)\times14.13\approx2.14$ $\mu$nat/token, matching Table~\ref{tab:tests}.

Why does the inactive-step penalty differ from Appendix~\ref{app:subsets}? There each eligible \emph{run} has equal weight. In Table~\ref{tab:decomp}, each eligible \emph{step} has equal weight. A run with many inactive steps has more influence here.

We need the outcome to diagnose a mistake. We can decide whether to skip a correction in advance because the proposed scale is already known.
\clearpage
\section{How we compared fixed and rotating panels}\label{app:rep}

\paragraph{Which panels did we measure?}
Each of the nine model--dataset pairs used seeds 12041--12045. Each run had eight disjoint panels. Counting panels and steps from zero, we measured panels 0 and 1 at every step $t$, plus panel $t\bmod 8$ for rotation. When rotation selected 0 or 1, we reused that reading. This gave 274 distinct step--panel pairs per run and 12,330 in total.

The fixed schedule kept two histories and averaged the MAEs for panels 0 and 1. The rotating schedule kept one history across panel switches. Each schedule updated its EMA only from its selected readings. Each training run counted once.

\paragraph{What do the tests and intervals tell us?}
C1 through C4 follow the four rows of Table~\ref{tab:rep} in order. We specified the comparisons internally before training. Twelve exact two-sided paired sign tests compare win counts, with Holm correction across all twelve. Intervals describe the size of the mean saving. We resampled paired differences 10,000 times by run, seed or model--dataset pair. The supplement gives all three intervals. With five seed groups and nine model--dataset groups, the grouped intervals serve as sensitivity checks.

\begin{table}[!htbp]\centering
\caption{Read W/L as the number of runs in which the first method had lower or higher MAE. Saving equals the second method's MAE minus the first's ($\mu$nat/token). Brackets give 95\% percentile intervals over 45 runs or nine model--dataset groups.}\label{tab:pairrep}
\small\setlength{\tabcolsep}{3.4pt}
\begin{tabular}{llrrrr}\toprule
Setting & Comparison & W/L & Saving & Run interval & Group interval\\\midrule
C1 & Linear + EMA vs linear & 45/0 & $42.12$ & [$32.44$, $52.35$] & [$22.38$, $64.22$]\\
C1 & Linear + EMA vs HVP & 45/0 & $22.01$ & [$16.15$, $28.76$] & [$11.50$, $35.99$]\\
C1 & HVP + EMA vs HVP & 45/0 & $23.68$ & [$17.34$, $30.97$] & [$12.37$, $39.06$]\\\midrule
C2 & Linear + EMA vs linear & 45/0 & $34.68$ & [$25.81$, $43.74$] & [$15.50$, $55.30$]\\
C2 & Linear + EMA vs HVP & 0/45 & $-8.96$ & [$-11.31$, $-6.66$] & [$-14.12$, $-4.11$]\\
C2 & HVP + EMA vs HVP & 5/40 & $-0.27$ & [$-0.41$, $-0.13$] & [$-0.533$, $-0.003$]\\\midrule
C3 & Linear + EMA vs linear & 42/3 & $23.51$ & [$15.92$, $31.61$] & [$9.82$, $38.65$]\\
C3 & Linear + EMA vs HVP & 20/25 & $4.88$ & [$-0.59$, $11.35$] & [$-3.08$, $14.59$]\\
C3 & HVP + EMA vs HVP & 27/18 & $10.00$ & [$4.03$, $16.86$] & [$0.19$, $22.80$]\\\midrule
C4 & Linear + EMA vs linear & 43/2 & $29.29$ & [$20.38$, $38.86$] & [$10.08$, $50.04$]\\
C4 & Linear + EMA vs HVP & 0/45 & $-15.97$ & [$-20.01$, $-12.15$] & [$-24.37$, $-8.28$]\\
C4 & HVP + EMA vs HVP & 5/40 & $-0.31$ & [$-0.49$, $-0.16$] & [$-0.56$, $-0.13$]\\
\bottomrule\end{tabular}\end{table}

\paragraph{What can the average hide?}
With mixed derivatives and rotating panels (C3), linear plus EMA reduced pooled MAE by 5.67\% relative to HVP but won only 20 runs. Both intervals include zero. With matched derivatives (C2 and C4), HVP won every run. Adding EMA to matched HVP produced a smaller but consistent penalty (adjusted $p<10^{-6}$ in each setting).

\paragraph{Numerical checks.}
On a Pythia development run, the smallest finite differences were unstable. We expanded the perturbation grid from 0.001, 0.003 and 0.01 to include 0.03, 0.06 and 0.1. The lowest relative vector error was 2.53\%, which leaves uncertainty about derivative accuracy. We also restarted one interrupted run from the beginning. All 2,456 non-timing values available through step 60 matched the completed run.

\paragraph{Why are there two block-shuffle results?}
In the main AdamW analysis we shuffled individual errors \emph{within} ten-step blocks (1,000 permutations per run, seed 349041). This broke up neighboring errors but kept each block's distribution. The gain was 32.76\%, falling to 1.23\% with unrestricted shuffling. A later audit moved \emph{whole} blocks (500 permutations per run, seed 42). Most neighboring errors stayed together. The gain was 36.09\%, falling to 1.24\% with unrestricted shuffling. Replaying both procedures on the same recorded runs recovered both results.
\clearpage
\section{Why linear errors resemble curvature}\label{app:history}

\paragraph{What can we explain after the step?}
Let $y_t$ denote the FP32 loss change, $b_t$ the independent linear forecast and $\widetilde b_t$ the linear term in the HVP calculation. The curvature contribution is $k_t=h_t-\widetilde b_t=\tfrac12 d_t^\top H_t d_t$. Adding and subtracting the HVP forecast and its linear term splits the observed miss into three parts.
\begin{equation}
\underbrace{y_t-b_t}_{\text{linear error}}
= \underbrace{k_t}_{\text{curvature}}
+ \underbrace{(y_t-h_t)}_{\text{second-order error}}
+ \underbrace{(\widetilde b_t-b_t)}_{\text{slope difference}} .
\end{equation}
With matched derivatives and rotation, the last two terms were small. HVP had MAE 3.15 $\mu$nat/token and the mean absolute slope difference was below 0.001 $\mu$nat/token. The pooled Pearson correlation between the linear error and curvature was 0.9957 across 4,500 observations. Both quantities describe the \emph{same} step. This close agreement alone cannot tell us whether we can predict the next one.

\paragraph{What could we have predicted before the step?}
For a sequence $x$, let $A_{t-1}(x)$ denote the half-weight EMA through step $t-1$. The first correction is zero and the first observation initializes the average. We compare a correction based on past linear errors (left) with one based on past curvature (right).
\begin{equation}
b_t+A_{t-1}(y-b) \qquad\text{and}\qquad b_t+A_{t-1}(k).
\end{equation}
Neither forecast uses the current outcome $y_t$ or current curvature $k_t$. Only the second needs earlier HVP calculations. Because the average is linear, the gap between the corrections equals the average of the last two terms above over earlier steps. When HVP is accurate, the corrections may agree even if both are poor forecasts. Table~\ref{tab:hist} checks each against leaving the linear forecast alone.

\textbf{Two targets give two gains.} With FP32 derivatives and rotation, adding past curvature to the linear forecast cut loss-change MAE by 60.18\%. Using that same history to predict curvature itself cut MAE by 60.61\% against zero. Appendix~\ref{app:direct} compares the latter prediction with one using past linear errors.

\begin{table}[!htb]\centering
\caption{Matched FP32 derivatives with rotation. The first three numeric columns show percentage reductions relative to linear. The last two explain why a family with large initial errors can dominate the pooled gain even though each family contributes 15 runs.}\label{tab:family}
\small\setlength{\tabcolsep}{6pt}
\begin{tabular}{lrrrrr}\toprule
& Pooled & Mean run & Past curvature & Linear MAE & Share of total\\
Family & EMA gain & EMA gain & gain (pooled) & ($\mu$nat/token) & EMA saving (\%)\\\midrule
Pythia & 70.98 & 71.07 & 70.27 & 88.64 & 71.61\\
Qwen & 63.07 & 51.49 & 63.24 & 33.79 & 24.25\\
SmolLM2 & 15.95 & 26.80 & 16.41 & 22.79 & 4.14\\
All & 60.50 & 49.79 & 60.18 & 48.40 & 100.00\\
\bottomrule\end{tabular}
\end{table}

\paragraph{How we checked order and weighting.}
The expanding average gives all $t-1$ past signed errors equal weight. For the shuffle we reordered each run's errors independently 1,000 times, recomputed EMA and scored it in each new order. We averaged the pooled gains over draws. Fixed panels kept separate histories. Rotation used one history across panels. The supplementary replay uses seed 349041 and reports the run-level inputs to Table~\ref{tab:family}. These exploratory checks reuse follow-up observations and fall outside the twelve planned comparisons.
\clearpage
\section{How the earlier experiments shaped the correction}\label{app:early}
\begin{figure}[!htb]\centering\includegraphics[width=\linewidth]{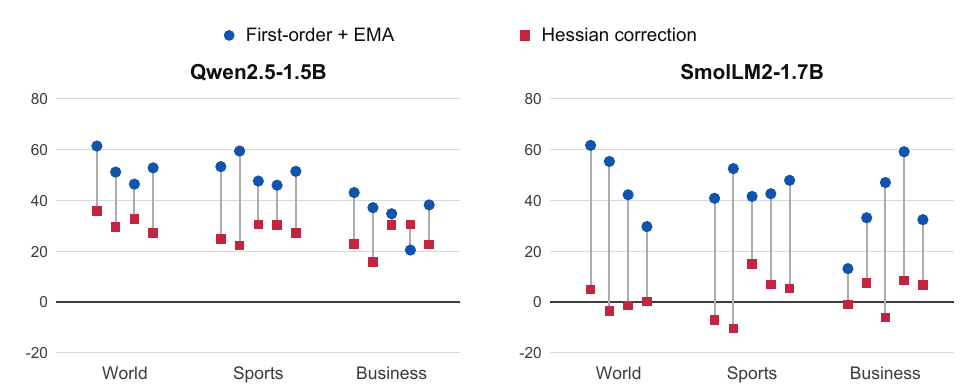}\caption{Each line pairs two forecasts on one development run. Both gains use the same linear forecast as the baseline. Blue circles show linear plus EMA and red squares show HVP. HVP won only on Qwen Business, seed 9044.}\label{fig:early}\end{figure}

We compared 22 forecasts in 28 controller runs of 100 steps. We shuffled AG News World, Sports and Business articles using seeds 9041--9045 and excluded one World pilot per model. The half-weight EMA beat linear in all 28 runs and HVP in 27 (Figure~\ref{fig:early}). We therefore used the same weight for both models in the main study, even though SmolLM2 did better with weight 0.75 (Appendix~\ref{app:methods}).

\textbf{Longer runs.} We extended 16 runs from seeds 9041--9043, excluding both pilots. EMA reduced error in each continuation over steps 101--300.

\textbf{Very small steps.} We also tested three disjoint samples of 100 GSM8K questions with seeds 10041--10045. Qwen's controller allowed only 13 active steps in 1,500 decisions. EMA increased error. This led us to test whether skipping the correction on inactive steps would help (Section~\ref{sec:activity}).

\begin{table}[!htb]\centering\caption{Earlier controller experiments. The first three rows give pooled EMA reductions in FP32 error relative to linear. The last three rows are post hoc diagnostics on the original 28 AG News runs.}\label{tab:early}\setlength{\tabcolsep}{4pt}\small\begin{tabular}{lrr}\toprule
Comparison & Qwen & SmolLM2 \\\midrule
AG News, steps 1--100 & 48.03\% & 45.76\% \\
AG News, steps 101--300 & 41.16\% & 37.05\% \\
GSM8K, steps 1--100 & $-$37.56\% & 27.27\% \\
Equal weighting of all prior errors & 20.01\% & 4.41\% \\
EMA after shuffling within ten-step blocks & 34.66\% & 25.05\% \\
EMA after shuffling within entire runs & $-$3.01\% & $-$20.15\% \\
\bottomrule\end{tabular}\end{table}
\textbf{Does order matter?} Both models showed the same pattern (Table~\ref{tab:early}). The original order gave the largest gain. Shuffling within ten-step blocks preserved some of it. Shuffling across a whole run made the correction harmful. The controller refreshes gradients every ten steps, which complicates the block comparison. AdamW also showed a dependence on order without this refresh affecting its updates (Section~\ref{sec:order}).

\clearpage
\section{How we scored predictions of curvature}\label{app:direct}

We reuse the 45 AdamW runs with matched FP32 derivatives and rotating panels (Table~\ref{tab:rep}). For a proposed decrement $d_t$, the current HVP gives the target $k_t=\tfrac12 d_t^\top H_t d_t$. Our prediction is the half-weight EMA $A_{t-1}(r)$ of past linear errors $r_j=y_j-b_j$ for $j<t$. The same average serves two purposes. We can add it to the linear forecast or use it directly as a prediction of curvature. Each has a different baseline.

\begin{align}
\text{Loss change:}\quad
 & |y_t-(b_t+A_{t-1}(r))| \qquad &&\text{versus } |y_t-b_t|,\\
\text{Curvature term:}\quad
 & |k_t-A_{t-1}(r)| &&\text{versus } |k_t|.
\end{align}
We predict zero curvature on the first step. We score each forecast before adding the new error to the history. Table~\ref{tab:direct} compares seven rules over 100 steps. Appendix~\ref{app:size} extends the comparison to 20 predictors.

\begin{table}[!htb]\centering
\caption{Predicting the current curvature term. MAE uses $\mu$nat/token. Gain compares pooled MAE with predicting zero. The last column counts runs where EMA of past errors beat the method on that row. There were no ties with other rules.}\label{tab:direct}
\small\setlength{\tabcolsep}{6pt}
\begin{tabular}{llrrr}\toprule
History available & Rule & MAE & Gain (\%) & Wins for error EMA\\\midrule
None & Predict zero & 47.90 & 0.00 & 43/45\\
Linear errors & Expanding mean & 33.32 & 30.45 & 41/45\\
 & Most recent & 21.42 & 55.29 & 41/45\\
 & EMA & 18.77 & 60.81 & ---\\\midrule
Curvature terms & Expanding mean & 34.07 & 28.87 & 41/45\\
 & Most recent & 21.36 & 55.41 & 41/45\\
 & EMA & 18.87 & 60.61 & 18/45\\
\bottomrule\end{tabular}
\end{table}

\paragraph{Does the gain persist in the second half of a run?}
We let the averages accumulate over the first 50 steps, then scored steps 51--100 without resetting them. To test whether the same run mattered, we also predicted $k_{i,t}$ in run $i$ by averaging $A_{t-1}(r)$ over the four other seeds for its model and dataset. This offline comparison aligns the step index and leaves out the run being scored.

\begin{table}[!htb]\centering
\caption{Curvature forecasts from each run's own EMA. Gain uses the reference on that row. A win means lower MAE over the indicated steps. Intervals describe absolute savings in $\mu$nat/token.}\label{tab:windows}
\small\setlength{\tabcolsep}{5pt}
\begin{tabular}{llrrrrr}\toprule
Steps & Reference & Ref. MAE & Own MAE & Gain (\%) & Wins & 95\% interval\\\midrule
1--100 & Last error & 21.42 & 18.77 & 12.36 & 41/45 & [0.93, 4.99]\\
1--50 & Last error & 21.58 & 19.68 & 8.81 & 40/45 & [0.45, 3.77]\\
51--100 & Last error & 21.25 & 17.86 & 15.97 & \textbf{45/45} & [1.13, 7.13]\\
1--100 & Other seeds & 23.94 & 18.77 & \textbf{21.60} & 34/45 & [1.72, 9.00]\\
\bottomrule\end{tabular}
\end{table}

All nine model--dataset groups favored EMA over the last error on average across 100 steps. We resampled these groups 10,000 times, keeping the five seeds together because they share comparison runs. The percentile intervals are descriptive. The shorter window overlaps the full sample, so it provides no independent replication.

\paragraph{How much do large errors matter?}
Against zero, pooled MAE fell by 71.32\% for Pythia, 63.19\% for Qwen and 16.30\% for SmolLM2. Pooling errors before computing the percentage reduction gives 60.81\%. Computing a percentage for each run and averaging the 45 percentages gives 50.47\%. Large initial errors carry more weight in the first calculation.

\paragraph{Do past errors outperform past curvature?}
Using past errors requires only loss readings and linear forecasts. Using past curvature requires earlier HVPs. The error-based average saved 0.10 $\mu$nat/token on average, with a group interval of $[-0.11,0.42]$, and won in 18 of 45 runs. This post hoc comparison leaves both superiority and equivalence unresolved.

\clearpage
\section{How much of the advantage comes from Pythia?}\label{app:familycheck}

Pythia contributed 71.50\% of the absolute saving when we compared EMA with predicting zero curvature. Against the other seeds' forecasts, it contributed 50.81\%. To see how much the result depended on the models we chose, we left out one family at a time.

\paragraph{What stays fixed?}
Both forecasts target the same curvature term on each of 100 updates. One uses this run's earlier linear errors. The other averages the corresponding forecasts from its four peers. All comparisons use matched FP32 derivatives and rotating panels. Leaving out a family changes which runs we summarize. The forecasts on the remaining runs stay exactly the same.

\begin{table}[!htb]\centering
\caption{Same-run versus peer forecasts of curvature. MAE is in $\mu$nat/token. Gain compares pooled MAE against the peer mean. Wins count individual runs favoring their own history. The last column counts model--dataset pairs with a positive mean saving across five seeds. The rows overlap.}\label{tab:subsets}
\small\setlength{\tabcolsep}{6pt}
\begin{tabular}{lrrrrr}\toprule
Runs included & Other seeds & Own history & Gain (\%) & Wins & Pairs\\\midrule
All three families & 23.94 & 18.77 & 21.60 & 34/45 & 8/9\\
Without Pythia & 19.41 & 15.59 & \textbf{19.66} & 20/30 & 5/6\\
Without Qwen & 26.89 & 21.97 & 18.29 & 24/30 & 5/6\\
Without SmolLM2 & 25.53 & 18.75 & 26.58 & 24/30 & 6/6\\\midrule
\multicolumn{6}{l}{\emph{Qwen and SmolLM2 only, by dataset}}\\
GSM8K & 47.02 & 35.20 & 25.13 & 10/10 & 2/2\\
AG News & 8.56 & 8.99 & $-5.01$ & 5/10 & 1/2\\
IMDb & 2.66 & 2.59 & 2.38 & 5/10 & 2/2\\
AG News and IMDb & 5.61 & 5.79 & $-3.26$ & 10/20 & 3/4\\
\bottomrule\end{tabular}
\end{table}

\paragraph{Why can the pooled gain look large?}
Without Pythia, GSM8K supplies one third of the 3,000 forecasts. Using a run's own history saved 11.82 $\mu$nat/token on GSM8K but cost 0.18 on the other two datasets combined. Across all 30 runs, the mean saving was 3.82 $\mu$nat/token. Dividing by the peers' mean error of 19.41 gives 19.66\% using unrounded values. This calculation gives greater weight to datasets with larger baseline errors.

\paragraph{How uncertain is the estimate?}
We repeated the bootstrap in Appendix~\ref{app:direct} on the six remaining model--dataset pairs. Each of 10,000 draws sampled six pairs with replacement, keeping the five seeds within each pair together. Without Pythia, the descriptive 95\% interval for the mean saving was $[-0.30,9.39]$ $\mu$nat/token. Without Qwen it was $[1.71,7.86]$. Without SmolLM2 it was $[2.49,11.28]$.

\paragraph{What can we conclude?}
The pooled gain stayed positive whichever family we omitted. Once we removed Pythia, the interval included zero and the direction of the effect differed by dataset. This post hoc analysis shows how the mix of models and datasets affects the result. Testing a new model family would require new runs.
\clearpage
\section{Does step size explain why the same run sometimes wins?}\label{app:size}
A large step can produce a large curvature term even when the shape of the loss surface stays the same. We checked whether this explains the advantage of a run's own history. These exploratory comparisons predict $k_t$ from errors through step $t-1$ on the same 45 matched FP32 runs under rotation.

\paragraph{Accounting for step size.}
Write the squared length as $u_t=\|d_t\|^2$ and the direction as $v_t=d_t/\|d_t\|$. Then $k_t=u_t v_t^\top H_t v_t/2$. We include decay in the proposed decrement. All 4,500 lengths were positive. For an exact step with matched derivatives, $2|r_t|/u_t$ gives the optimal point-wise smoothness of \citet[Eq.~9]{mishkin}. We keep the sign by averaging $r_t/u_t$.

We divide each past error by its squared step length before averaging. Let $A_{t-1}$ denote half-weight EMA or the mean of the last two errors. For run $i$ and its four peers $P_i$, the adjusted forecasts are
\begin{equation}
 \widehat{k}^{\rm own}_{i,t}=u_{i,t} A_{t-1}(r_i/u_i),
 \qquad
 \widehat{k}^{\rm other}_{i,t}=\frac{u_{i,t}}{4}\sum_{j\in P_i} A_{t-1}(r_j/u_j).
\end{equation}
Both forecasts use the current run's known squared step length to restore the scale. Setting all squared lengths to one recovers the unadjusted forecasts.

\begin{table}[!htb]\centering
\caption{Curvature MAE using the other four seeds or the run's own history. A positive gain favors the run's own history. Wins count runs and pairs count model--dataset combinations favoring it. Rows below the line show adjusted results for subsets.}\label{tab:size}
\small\setlength{\tabcolsep}{4pt}
\begin{tabular}{lrrrrrr}\toprule
Rule or subset & Other seeds & Own & Gain (\%) & Wins & Pairs & Saving [95\% interval]\\\midrule
EMA & 23.94 & 18.77 & 21.60 & 34/45 & 8/9 & 5.17 [1.72, 9.00]\\
Two-error mean & 24.20 & 19.16 & 20.83 & 34/45 & 7/9 & 5.04 [1.59, 9.02]\\
Adjusted EMA & 22.71 & 18.73 & 17.52 & 33/45 & 7/9 & 3.98 [1.19, 7.18]\\
Adjusted two-error mean & 22.90 & 19.07 & 16.74 & 32/45 & 6/9 & 3.83 [1.05, 7.20]\\
\midrule
EMA without Pythia & 18.94 & 15.96 & 15.75 & 19/30 & 4/6 & 2.98 [$-0.41$, 7.66]\\
EMA without GSM8K & 12.92 & 11.16 & 13.60 & 19/30 & 4/6 & 1.76 [$-0.41$, 4.11]\\
EMA without both & 5.48 & 5.76 & $-5.05$ & 10/20 & 2/4 & $-0.28$ [$-0.96$, 0.14]\\
Two-error mean without both & 5.63 & 6.00 & $-6.52$ & 8/20 & 1/4 & $-0.37$ [$-1.05$, 0.04]\\
\bottomrule\end{tabular}
\end{table}

\paragraph{How much does the averaging rule matter?}
Each rule predicts zero at the first step. Moving means use the available errors until the window fills. We fit autoregressive (AR), recursive least squares (RLS) and Kalman predictors in nats (Appendix~\ref{app:methods}).

\begin{table}[!htb]\centering
\caption{Predicting curvature over 100 steps. Positive gains and savings favor half-weight EMA (MAE 18.77) over the method on that row. Wins count runs in which EMA had lower error.}\label{tab:short}
\small\setlength{\tabcolsep}{5pt}
\begin{tabular}{lrrrr}\toprule
Alternative & MAE & Gain (\%) & Wins & Saving [95\% interval]\\\midrule
Mean of last 2 errors & 19.16 & 2.05 & 34/45 & 0.394 [$-0.081$, 1.031]\\
Mean of last 4 errors & 19.33 & 2.88 & 23/45 & 0.557 [$-0.103$, 1.400]\\
Mean of last 8 errors & 21.35 & 12.07 & 21/45 & 2.577 [0.004, 5.552]\\
EMA, weight 0.25 & 20.30 & 7.53 & 22/45 & 1.529 [$-0.190$, 3.547]\\
EMA, weight 0.75 & 19.59 & 4.17 & 36/45 & 0.817 [$-0.073$, 1.991]\\
AR(1) & 21.66 & 13.34 & 44/45 & 2.889 [2.046, 3.913]\\
AR(2) & 20.31 & 7.60 & 41/45 & 1.543 [1.096, 2.030]\\
RLS & 21.54 & 12.88 & 44/45 & 2.775 [1.957, 3.829]\\
Kalman filter & 19.62 & 4.35 & 19/45 & 0.854 [$-0.396$, 2.257]\\
\bottomrule\end{tabular}
\end{table}

\paragraph{Reading the uncertainty.}
We report MAE and absolute savings in $\mu$nat/token. We drew 10,000 resamples of model--dataset pairs (four to nine per subset), keeping seeds together. The percentile intervals are descriptive, with no adjustment for multiple comparisons. An interval spanning zero leaves the direction uncertain and cannot establish equivalence.

\clearpage
\section{How we tested the predictions on fresh examples}\label{app:fresh}
\paragraph{What we fixed before training.}
We saved the plan and data locally. Before training, we fixed a slot index check and recomputed the hash without changing the plan or samples. The hashes have no independent timestamps. After a pause, we restarted the first SmolLM2 run with no saved updates.

We used AdamW ($\beta_1=0.9$, $\beta_2=0.999$, $\epsilon=10^{-8}$, decay 0.01), initialization seeds 13041--13070 and data seeds 23041--23070. We hashed identifiers to assign each article, repository or paper to one run and one role. We checked for ten-word overlap between roles. All 3,000 training blocks and 24,000 held-out monitoring blocks had distinct token hashes. We scored next-token loss on prefixes from the training splits.

\paragraph{What the tests compare.}
We replayed 17 curvature and 19 loss forecasts over all 100 steps. EMA starts at zero and uses the first error at step two. H3 compares half-weight EMA with the four peers' mean EMA. H4 adjusts both for step size (Appendix~\ref{app:size}). Only H5 scores loss change, comparing linear plus EMA with linear. The other tests score predictions of $k_t$.

\begin{table}[!htb]\centering
\caption{MAE in $\mu$nat/token. Wins count runs with lower MAE out of 30. A cell is one model and domain averaged over five seeds. The Cells column counts how many of the six favor the proposed rule. H6 uses the margin below. Holm adjustment applies separately to primary (H3, H4) and secondary (H1, H2, H5) tests.}\label{tab:fresh}
\small\setlength{\tabcolsep}{4.2pt}
\begin{tabular}{llrrrrr@{\hspace{1.6em}}r@{\hspace{1.6em}}r}\toprule
Test & Reference & Ref. & Own & Gain (\%) & Wins & Cells & Raw $p$ & Holm $p$\\\midrule
H3 & Other seeds &34.03&24.10&29.18&25&4&0.34375&0.68750\\
H4 & Adjusted peers &33.22&23.88&28.11&23&4&0.34375&0.68750\\\midrule
H1 & Zero &41.88&24.10&42.45&30&6&0.01563&0.04688\\
H2 & Last error &22.91&24.10&$-5.21$&23&5&0.10938&0.10938\\
H5 & Linear (loss) &42.16&25.34&39.89&30&6&0.01563&0.04688\\\midrule
H6 & EMA of past $k$ &25.22&24.10&4.43&22&6&0.01563&---\\
\bottomrule\end{tabular}\end{table}

\begin{table}[!htb]\centering
\caption{Mean savings by model and domain ($\mu$nat/token). Positive values favor the run's own correction. H6 gives savings before adding its tolerance. The last row gives descriptive 95\% intervals for H1--H5 from 10,000 resamples of the six cells with replacement (seed 413).}\label{tab:freshcells}
\small\setlength{\tabcolsep}{3.7pt}
\begin{tabular}{llrrrrrr}\toprule
Model & Domain & H3 & H4 & H1 & H2 & H5 & H6\\\midrule
Qwen & WikiText &$-0.02$&$-0.12$&5.60&0.68&5.51&$-0.010$\\
Qwen & Python &5.44&4.19&8.33&2.51&8.04&0.060\\
Qwen & Abstracts &9.53&8.37&35.03&2.56&35.06&0.626\\
SmolLM2 & WikiText &$-0.13$&$-0.19$&6.44&0.76&6.34&$-0.004$\\
SmolLM2 & Python &1.76&1.47&6.70&0.37&6.66&0.037\\
SmolLM2 & Abstracts &43.01&42.31&44.56&$-14.05$&39.31&5.995\\\midrule
\multicolumn{2}{l}{Mean saving}&9.93&9.34&17.78&$-1.19$&16.82&1.117\\
\multicolumn{2}{l}{95\% interval}&[1.15,23.98]&[0.84,23.22]&[6.52,30.62]&[$-6.43$,1.93]&[6.40,28.18]&---\\
\bottomrule\end{tabular}\end{table}

\paragraph{Why four wins out of six did not pass.}
We use the upper tail of $\mathrm{Binomial}(6,0.5)$, assuming independent cell signs with win probabilities at most one half. Ties count as non-wins. Each primary test requires positive mean savings and Holm $p\leq0.05$. Four wins give raw $p=0.34375$, so substantial average savings can coexist with a failed consistency test. Cells share domains or models, and peer histories overlap within cells. Resampling describes how cell composition affects the mean. Even a positive interval cannot establish consistency.

\paragraph{Exploratory tolerance.}
H6 added 5\% of the zero forecast's MAE to each cell's saving. All six margins were positive, averaging 3.21 [0.70, 6.80]. This met the exploratory rule ($p<0.05$ and a positive lower bound). The chosen tolerance cannot establish equivalence.

\clearpage
\section{Where errors transfer and what measurement costs}\label{app:transfer}
\subsection{Which domains account for the difference?}
Abstracts contributed 90.44\% of the net saving against the adjusted peer mean (Table~\ref{tab:freshcells}) and 94.07\% against the adjusted peer median. In exploratory checks, leaving out abstracts reduced the gain against the mean from 28.11\% to 13.18\%. Against the median it fell from 25.77\% to 7.73\%. Leaving out only SmolLM2 on abstracts gave an 11.02\% gain against the median.

\textbf{Why the average depends on how we count.} The pooled gain divides the sum of MAE reductions by the sum of baseline MAEs. This gives more weight to runs with larger initial errors. Giving each run equal weight, the mean gain against the adjusted peer median was 12.81\% and the median gain was 10.82\%.

Counting wins ignores how much a method wins or loses by. EMA beat the last error in 23 of 30 runs. Five model--domain combinations together saved 6.89 $\mu$nat/token, but one lost 14.05. The mean run-level gain was 4.94\%, yet pooled error rose by 5.21\%.

\paragraph{Would a simpler average suffice?}
On fresh examples, the last two errors averaged together gave curvature MAE of 23.78, compared with 24.10 for EMA. EMA won 24 runs but raised pooled error by 1.38\%. For the two-error mean, using the same run in place of peers reduced error by 31.30\% before step-size adjustment and 30.28\% afterward. Both favored the same run in 23 of 30 runs. We chose this shorter-window peer comparison after the prospective tests and reused the same observations. It provides no independent confirmation.

\subsection{Can errors from one panel help on another?}
We returned to the 45 matched FP32 runs with two fixed panels. We used the past errors on panel A to correct the forecast on B, then did the reverse. Both histories stop before the current update. We averaged the two MAEs within each run. Only the source of the correction changed. The optimizer followed the same path.

Using the other panel's history reduced loss-change MAE from 46.54 to 23.90 $\mu$nat/token (48.65\%) and curvature MAE from 46.05 to 23.58 (48.79\%). Both improved in 40 of 45 runs. Using the target panel's own history cut curvature MAE further to 10.99 and won all 45 comparisons against transfer. Some information carries across panels, but repeated examples still help. Both panels recur here, so this test cannot estimate performance on entirely new examples.

\subsection{How much does the correction cost?}
Most of the extra work lies in measuring loss. In an earlier test on one fixed proposal per model, a linear forecast took 110 ms on Qwen and 99 ms on SmolLM2. With FP32 feedback, times rose to 207 and 202 ms. HVP took 234 and 221 ms. Both copies stayed in memory. Individual probe timings cannot establish a training speedup.

\textbf{Measuring less often.} In a separate 100-decision GSM8K test, we read FP32 loss every fourth step. Monitoring time fell from 12.10 to 3.02 seconds for Qwen and from 11.50 to 2.82 seconds for SmolLM2. At each reading we divided the accumulated forecast error by the number of steps since the last reading before updating EMA. SmolLM2's 6.97\% error reduction retained only 25.55\% of the benefit of continuous feedback. Qwen had no positive continuous benefit to retain.

\paragraph{Recorded compute.}
The main study took 107.9 minutes excluding setup and replay. Interruptions and thermal throttling limit comparisons with the 45 follow-up runs. The 30 fresh runs took 46.58 minutes on one RTX 5090 Laptop GPU with peak allocated memory of 14.95 GiB. This total includes pacing but excludes model loading, the pause and external checks. Several forecasts share derivatives, so their combined time cannot tell us the cost of running any one forecast alone.

\clearpage
\section{What shuffling reveals and where loss rose}\label{app:freshorder}

We used the same 30 runs and 3,000 updates as Section~\ref{sec:fresh} for two exploratory checks. First we tested whether a persistent bias could explain the gain. Then we traced the loss increases in Table~\ref{tab:warnings} to their domains. The planned tests in Appendix~\ref{app:fresh} remain unchanged.

\subsection{What changes when we keep the errors but change their order?}

We kept each run's 100 signed linear errors and changed their order in two ways. The \emph{local shuffle} reordered the errors inside each successive ten-step block, leaving the blocks in place. The \emph{full shuffle} mixed all 100 errors. Both preserve the run's average error and uncorrected MAE. Only the local shuffle preserves the distribution within each ten-step block.

For each new sequence we started with zero correction and used the first error to initialize the half-weight EMA for step two. At each position we scored the absolute difference between the error there and the EMA of the preceding errors. For each of 1,000 draws per scheme, we shuffled independently within runs and calculated the pooled percentage reduction in MAE. The supplement uses NumPy's \texttt{default\_rng} with seed 413.

\begin{table}[!htb]\centering
\caption{Percentage reduction in loss-change MAE relative to linear. Negative values mean the correction hurt. Shuffled entries average over draws. Brackets give the 2.5th and 97.5th percentiles across permutations of these records.}\label{tab:freshorder}
\small\setlength{\tabcolsep}{6pt}
\begin{tabular}{lrrrr}\toprule
Domain & Runs & Chronological & Within blocks of ten & Across all 100 steps\\\midrule
WikiText & 10 & 58.31 & 54.87 [53.94, 55.89] & 8.09 [6.03, 10.40]\\
Python & 10 & 34.79 & 24.28 [22.07, 26.96] & $-20.79$ [$-23.86$, $-17.68$]\\
Abstracts & 10 & 39.06 & 17.23 [14.69, 19.71] & $-20.98$ [$-23.99$, $-17.91$]\\\midrule
All domains & 30 & 39.89 & 21.43 [19.47, 23.33] & $-18.61$ [$-20.99$, $-16.22$]\\
\bottomrule\end{tabular}
\end{table}

The local shuffle preserved most of the WikiText gain but cut the gain on abstracts by more than half. Shuffling all 100 errors reversed the gain on Python and abstracts. WikiText still gained 8.09\%.

A constant bias alone cannot explain this pattern. The full shuffle breaks up neighboring errors and mixes periods of training with different error distributions. It cannot separate these effects. Both shuffles can put future errors first, so they serve only as offline diagnostics.

\subsection{Which domains accounted for the increases in loss?}

\begin{table}[!htb]\centering
\caption{Each domain contributed 1,000 steps. The first two numeric columns count all rises and those passing the magnitude screen. Each remaining pair gives hits and false alarms (FA) on all steps for one forecast. Both EMA rules correct linear.}\label{tab:freshdomains}
\small\setlength{\tabcolsep}{5pt}
\begin{tabular}{lrrrrrrrrrr}\toprule
& \multicolumn{2}{c}{Rises} & \multicolumn{2}{c}{Linear} & \multicolumn{2}{c}{EMA 0.50} & \multicolumn{2}{c}{EMA 0.75} & \multicolumn{2}{c}{HVP}\\
\cmidrule(lr){2-3}\cmidrule(lr){4-5}\cmidrule(lr){6-7}\cmidrule(lr){8-9}\cmidrule(lr){10-11}
Domain & All & Screened & Hits & FA & Hits & FA & Hits & FA & Hits & FA\\\midrule
WikiText & 0 & 0 & 0 & 0 & 0 & 0 & 0 & 0 & 0 & 0\\
Python & 91 & 58 & 86 & 0 & 90 & 2 & 90 & 1 & 90 & 0\\
Abstracts & 39 & 16 & 30 & 0 & 37 & 2 & 37 & 1 & 39 & 1\\\midrule
All domains & 130 & 74 & 116 & 0 & 127 & 4 & 127 & 2 & 129 & 1\\
\bottomrule\end{tabular}
\end{table}

Loss rose in all ten Python runs and nine of ten abstract runs. Half-weight EMA caught four more rises than linear on Python and seven more on abstracts, with two false alarms in each domain. WikiText had no rises, so recall is undefined there. The retrospective screen retained 900 steps per domain. All four rules caught the 58 screened rises on Python and the 16 on abstracts without false alarms.

\clearpage
\section{How we removed training trends before shuffling}\label{app:detrend}

\paragraph{Four versions of the same sequence.}
For run $i$ and step $t$, start with the signed linear error $r_{it}=y_{it}-b_{it}$ in Appendix~\ref{app:methods}. Set $z_{it}=r_{it}-g_{it}$, where $g_{it}$ is the pattern we remove. We analyze four alternatives separately.
\begin{enumerate}\setlength{\itemsep}{1pt}\setlength{\parskip}{0pt}
\item \textbf{None.} Set $g_{it}=0$ to recover the original errors.
\item \textbf{Straight line.} Fit an intercept and a slope by ordinary least squares within each run. Use the fitted values as $g_{it}$. The 100 step indices are equally spaced from $-1$ to $1$.
\item \textbf{Quadratic curve.} Add the squared step index to the preceding regression and refit.
\item \textbf{Same-step peer mean.} Set $g_{it}$ to the mean of the other four seeds' errors at step $t$ for the same model and domain. H3 and H4 instead use earlier peer histories to predict curvature.
\end{enumerate}

\paragraph{Scoring and shuffling.}
For each sequence we compare $|z_{it}|$ with $|z_{it}-A_{t-1}(z_i)|$. The half-weight EMA starts at zero and takes the first observation as the second prediction. We pool absolute errors before forming the percentage gain. We hold the fitted trend fixed and shuffle the deviations using Appendix~\ref{app:freshorder}'s two schemes. We reset NumPy's \texttt{default\_rng} to seed 413 for each transformation and draw 1,000 local orders followed by 1,000 full orders. For the peer check, the five seeds in a model--domain group move together to preserve their dependence at each step. Other shuffles are independent across runs.

\begin{table}[!htb]\centering
\caption{Error remaining after each adjustment. Baseline and EMA are chronological MAEs in $\mu$nat/token. Wins count runs in which EMA beats zero for that row's target. The last three columns give percentage gains. Brackets describe the middle 95\% of shuffled gains, conditional on these observations.}\label{tab:ordered54}
\setlength{\tabcolsep}{3.7pt}\small
\begin{tabular}{lrrrrrr}\toprule
Removed & Baseline & EMA & Wins & In order & Within blocks & Full shuffle\\\midrule
None & 42.16 & 25.34 & 30 & 39.89 & 21.43 [19.47, 23.33] & $-18.61$ [$-20.99$, $-16.22$]\\
Line & 36.10 & 25.78 & 29 & 28.59 & 7.25 [5.00, 9.48] & $-18.78$ [$-21.37$, $-16.16$]\\
Curve & 34.93 & 25.97 & 22 & 25.65 & 3.25 [0.86, 5.63] & $-19.56$ [$-21.97$, $-17.02$]\\
Peer mean & 35.03 & 30.68 & 17 & 12.41 & $-8.16$ [$-11.38$, $-4.15$] & $-29.01$ [$-32.40$, $-25.85$]\\
\bottomrule\end{tabular}\end{table}

\begin{table}[!htb]\centering
\caption{Which domains drive the comparison? The first two columns of results give loss-change MAE on the original data ($\mu$nat/token). Wins count runs favoring EMA over the last error. The remaining columns show chronological EMA gains (\%) over zero after removing each trend separately.}\label{tab:domains54}
\setlength{\tabcolsep}{5pt}\small
\begin{tabular}{lrrcrrr}\toprule
Domain & Last error & EMA & Wins & Line removed & Curve removed & Peer mean removed\\\midrule
WikiText & 4.93 & 4.23 & 10/10 & 17.46 & $-4.60$ & $-6.46$\\
Python & 15.24 & 13.77 & 9/10 & 20.40 & 15.91 & 3.30\\
Abstracts & 52.14 & 58.02 & 4/10 & 30.98 & 29.11 & 15.33\\\midrule
All domains & 24.10 & 25.34 & 23/30 & 28.59 & 25.65 & 12.41\\
\bottomrule\end{tabular}\end{table}

\paragraph{What the comparison leaves open.}
After removing a quadratic curve, EMA helped on Python and abstracts but hurt on WikiText. Using only the last deviation gave a pooled gain of 29.89\% under the same adjustment. The benefit of recent information therefore extends beyond one averaging rule. The fits can induce dependence and leave abrupt changes in the distribution of errors. The peer estimate also introduces noise from four other runs. These checks do not isolate a unique mechanism or add independent replications.

\clearpage
\section{Reproducing the three studies}\label{app:replay54}

\subsection{Which models and datasets did we use?}

Each loader reads \texttt{tokenizer.json} from the model snapshot in Table~\ref{tab:versions54}. The fresh study reuses the Qwen and SmolLM2 snapshots. The file digests are in \texttt{gpu/files.csv}, \texttt{replication/files.csv} and \texttt{fresh/data.json} in the supplement.

\begin{table}[!htb]\centering
\caption{Recorded repository revisions. Studies 1 and 2 use the first three text datasets. Study 3 uses the last three. The two WikiText shards come from the same revision.}\label{tab:versions54}
\setlength{\tabcolsep}{4pt}\small
\begin{tabular}{ll}\toprule
Repository & Revision\\\midrule
Qwen/Qwen2.5-1.5B & \texttt{8faed761d45a263340a0528343f099c05c9a4323}\\
HuggingFaceTB/SmolLM2-1.7B & \texttt{effd688a12921b4cc83e3312b6feb579f70f9c71}\\
EleutherAI/pythia-1.4b-deduped & \texttt{554d9c1bae3877f740aece41feb90f912cf9fedc}\\\midrule
fancyzhx/ag\_news & \texttt{eb185aade064a813bc0b7f42de02595523103ca4}\\
openai/gsm8k & \texttt{740312add88f781978c0658806c59bc2815b9866}\\
stanfordnlp/imdb & \texttt{e6281661ce1c48d982bc483cf8a173c1bbeb5d31}\\\midrule
Salesforce/wikitext & \texttt{b08601e04326c79dfdd32d625aee71d232d685c3}\\
code-search-net/code\_search\_net & \texttt{bd0cf261e357a3eb5c8fba490d23ec1a1cd59555}\\
gfissore/arxiv-abstracts-2021 & \texttt{e4c5fbd4dec8e46a5dc869216fe1c94cc585757a}\\
\bottomrule\end{tabular}\end{table}

\subsection{Which numerical settings matter?}

The archived training environment lists PyTorch 2.11.0+cu128, Transformers 4.57.3, Tokenizers 0.22.2 and NumPy 2.4.3. The fresh-run record specifies Python 3.12.3, CUDA 12.8, driver 573.13 and an RTX 5090 Laptop GPU. See \texttt{gpu/versions.txt} and \texttt{fresh/machine.json}. The latter describes the fresh runs only.

We stored frozen weights in BF16 and trained the adapters in FP32. We disabled dropout and TF32. For matched measurements we promoted the frozen weights to FP32 and synchronized the adapters. The fresh runs disabled autocast and used the math implementation of scaled dot-product attention for the FP32 copy. Section~2.4 explains which calculation supplies the feedback and score.

\subsection{How to check the numbers without training a model}

Use Python 3.12 with the versions in \texttt{requirements.txt} (NumPy 2.3.5 and pandas 3.0.1). Run \texttt{python verify.py} in the extracted supplement with assertions enabled. It checks the archive and rebuilds the results on the CPU in \texttt{generated/}.

\paragraph{Study 1.} \texttt{code/analysis.py} replays the 120 paths in \texttt{data/main.csv.gz}, including the 30 additional sensitivity runs. It checks 14,400 run-level MAEs across methods and precision combinations.

\paragraph{Study 2.} \texttt{replication/reproduce.py} reads \texttt{replication/observations.csv.gz} and reconstructs the four measurement settings on 45 AdamW paths. The history, curvature and control scripts in the same folder test the related comparisons.

\paragraph{Study 3.} \texttt{fresh/replay.py} checks the 30 raw paths against \texttt{fresh/observations.csv}. The scripts \texttt{fresh/diagnostics.py} and \texttt{revision\_v53/check.py} check the baselines, warnings and order effects. Run \texttt{python revision\_v54/detrend.py} for the comparisons in Section~\ref{sec:stage} and Appendix~\ref{app:detrend}. Run \texttt{python revision\_v55/check.py} for Appendix~\ref{app:checks55}.

This replay checks the analysis of recorded observations. Independent training would also require the original data and model files. The archive excludes weights, raw text and local launch instructions.
\clearpage
\section{How we checked domain effects, curvature and past-only forecasts}\label{app:checks55}

All three checks reuse the fresh runs. We chose the comparisons after inspecting the original results. They leave the planned tests in Appendix~\ref{app:fresh} unchanged.

\paragraph{How much does each domain contribute?}
For a group of runs, sum the absolute errors saved by the correction and divide by the net saving across all 30 runs. Negative savings count against the total. For detrended linear errors, abstracts contributed 90.67\% of the saving, including 70.48\% from SmolLM2 on abstracts alone. Pooling weights each observation equally, so large errors matter more. Giving the three domain percentages equal weight instead yields a mean gain of 13.47\%, compared with 25.65\% pooled.

\paragraph{What predicts curvature after detrending?}
Within each run, let $Q(x)$ be the fitted quadratic in step for all 100 values of $x$. Define $z=r-Q(r)$ for the signed errors and $u=k-Q(k)$ for the curvature terms from Appendix~\ref{app:history}. For both targets use $p_t=A_{t-1}(z)$, the half-weight EMA of earlier error deviations. For $x=z$ or $u$, compare $|x_t-p_t|$ with $|x_t|$. The fits use the complete series, so the deviations can depend on future values.

\begin{table}[!htbp]\centering
\caption{Predicting deviations from a fitted curve. MAEs are in $\mu$nat/token. Zero predicts no deviation. EMA uses the history of linear errors for both targets. Wins count runs with lower MAE than zero.}\label{tab:two55}
\small\setlength{\tabcolsep}{4.7pt}
\begin{tabular}{lrrrr@{\hspace{16pt}}rrrr}\toprule
& \multicolumn{4}{c}{Linear error deviation} & \multicolumn{4}{c}{Curvature deviation}\\
\cmidrule(lr){2-5}\cmidrule(lr){6-9}
Domain & Zero & EMA & Gain (\%) & Wins & Zero & EMA & Gain (\%) & Wins\\\midrule
WikiText &4.11&4.29&$-4.60$&3/10&4.01&4.22&$-5.05$&3/10\\
Python &16.95&14.25&15.91&9/10&17.13&14.28&16.61&9/10\\
Abstracts &83.73&59.36&29.11&10/10&82.45&55.50&32.69&10/10\\\midrule
Without abstracts &10.53&9.27&11.91&12/20&10.57&9.25&12.50&12/20\\
All domains &34.93&25.97&25.65&22/30&34.53&24.67&28.57&22/30\\
\bottomrule\end{tabular}\end{table}

\paragraph{How do we keep later steps out of the forecast?}
At each step $t$, fit a quadratic $q_t$ by least squares to $(s,r_s)$ for $s<t$. Compute deviations $d^{(t)}_s=r_s-q_t(s)$ for those same steps. Recompute the average from step one under the new fit. The trend alone predicts $b_t+q_t(t)$. The corrected forecast adds $A_{t-1}(d^{(t)})$. We score both against $y_t$ and use the same steps for all baselines. All histories include the initial observations, even when scoring starts later.

\begin{table}[!htbp]\centering
\caption{Forecasts using only earlier errors. Each window ends at step 100. The first five numeric columns give loss-change MAE in $\mu$nat/token. Gain and wins compare the curve plus EMA against the curve alone. Windows overlap and reuse all 30 runs.}\label{tab:past55}
\small\setlength{\tabcolsep}{4pt}
\begin{tabular}{lrrrrrrr}\toprule
Steps & Linear & Curve & Curve + EMA & Ordinary EMA & Last error & Gain (\%) & Wins\\\midrule
21--100 &44.25&44.64&31.68&28.76&27.61&29.04&26/30\\\midrule
11--100 &43.83&41.35&29.65&27.16&25.87&28.30&27/30\\
31--100 &40.46&42.28&29.63&27.49&27.28&29.93&26/30\\
51--100 &40.43&41.61&27.83&25.99&26.90&33.11&28/30\\
\bottomrule\end{tabular}\end{table}

The curve alone did slightly worse than the uncorrected linear forecast on steps 21--100. Removing abstracts left a 22.76\% gain over the curve alone (16 of 20 runs). The supplement's \texttt{revision\_v55/check.py} reproduces both tables and verifies that changing outcomes from step $t$ onward leaves the forecast at $t$ unchanged.
\clearpage
\section{Can scoring precision change which forecast we choose?}\label{app:choice}

FP32 is our reference for loss change, not an exact measure of generalization. We asked whether the choice of score changes the winning forecast. This analysis was designed after inspecting both studies. All choices below concern forecasts, never training updates.

\paragraph{Choose on four seeds, evaluate on the fifth.}
We used the 90 main Study~1 runs, grouped by model, dataset and optimizer. Within each group we chose the lowest mean absolute error (MAE) among the 30 rules in Appendix~\ref{app:all} on four seeds, breaking ties by method number. We chose once with BF16 scores and once with FP32 scores. We then evaluated both choices on the omitted seed under both scores. We repeated this for each seed. Feedback stayed in BF16 throughout. Changing the score never changed a forecast.

\begin{table}[!ht]\centering
\caption{MAE on omitted runs in $\mu$nat/token. Compare across each row. Wins count runs where the BF16 choice had lower error. The last four rows transfer the two rules selected on all 45 Study~1 AdamW runs to the same 45 Study~2 runs under two monitoring schedules.}\label{tab:choice}
\small\setlength{\tabcolsep}{6pt}
\begin{tabular}{llrrrr}\toprule
Test & Scored in & BF16 choice & FP32 choice & Wins & Ties\\\midrule
Study 1, omitted seed & BF16 & 2,965.51 & 3,419.89 & 87/90 & 3\\
 & FP32 & 1,788.65 & 77.10 & 0/90 & 3\\\midrule
Study 2, fixed & BF16 & 3,243.82 & 3,765.78 & 45/45 & 0\\
 & FP32 & 2,016.15 & 2.90 & 0/45 & 0\\
Study 2, rotating & BF16 & 3,858.50 & 3,713.02 & 1/45 & 0\\
 & FP32 & 850.74 & 3.15 & 0/45 & 0\\\bottomrule
\end{tabular}\end{table}

The BF16 choice reduced pooled MAE by 13.29\% under BF16 scoring but had 23.20 times the MAE of the FP32 choice under FP32 scoring. BF16 selected AR(2) 85 times and zero change five times. FP32 selected HVP 82 times and linear eight times. The three ties had zero error for both rules. Selecting on the other two models or the other two datasets within optimizer gave 85 reversals each. Folds overlap, so the counts are descriptive.

\paragraph{Do the selected rules transfer?}
On the Study~1 AdamW runs, BF16 selected AR(2) and FP32 selected HVP. We carried those rule choices into Study~2 with matched FP32 derivatives (Figure~\ref{fig:choice}). AR(2) fits weights on the two most recent linear errors using only earlier observations (M16). HVP uses current curvature (M02). Within each run we averaged MAE over two fixed panels with separate histories. Rotation used one history across eight panels.

\textbf{Does HVP drive the result?} Restricting the menu to linear, half-weight EMA and AR(2) selected AR(2) versus linear on the Study~1 AdamW runs. In Study~2, 45 fixed and two rotating rankings reversed. Fixed panels let adjacent changes share a noisy reading. Rotation breaks that link but also changes the texts. We cannot isolate the effect of reuse. The supplement's \texttt{revision\_v56/selection.py} reproduces the comparisons.
\end{document}